%% file: main.tex
\pdfoutput=1
\documentclass[10pt,twocolumn,letterpaper]{article}

\usepackage[pagenumbers]{cvpr}

\input{preamble}

\definecolor{cvprblue}{rgb}{0.21,0.49,0.74}
\usepackage[breaklinks,colorlinks,allcolors=cvprblue]{hyperref}

\def\confName{CVPR}
\def\confYear{2027}

\title{GameRecon: Benchmarking and Advancing Interactive World Reconstruction through Recursive Self-Improvement}

\author{
Hongmin Zhan$^{1,*}$\quad
Fanrui Zhang$^{1,*}$\quad
Guoxin Wang$^{2}$\quad
Yunwei Jiang$^{3}$\quad
Sizhuo Zhou$^{1}$\\
Tianqi You$^{1}$\quad
Jiawei Liu$^{1}$\quad
Zheng-Jun Zha$^{1}$\quad
Kaipeng Zhang$^{4}$\\[5pt]
{\normalsize $^{1}$University of Science and Technology of China\quad $^{2}$Institute of Automation, Chinese Academy of Sciences}\\
{\normalsize $^{3}$Shanghai Jiao Tong University\quad $^{4}$Shanda Group}\\[4pt]
{\normalsize \textbf{Project \& Code:} \href{https://github.com/learnmorezhan/GameRecon}{\texttt{https://github.com/learnmorezhan/GameRecon}}}
}

\begin{document}
\maketitle
\blfootnote{$^{*}$Equal contribution.}
\input{sec/0_abstract}
\input{sec/1_intro}
\input{sec/2_related_work}
\input{sec/3_benchmark}
\input{sec/4_benchmark_results}

\input{sec/5_method}
\input{sec/6_experiments}
\input{sec/7_conclusion}

{
    \small
    \bibliographystyle{ieeenat_fullname}
    \bibliography{main}
}

\clearpage
\maketitlesupplementary
\appendix
\input{sec/9_appendix}

\end{document}

%% file: preamble.tex
\usepackage[T1]{fontenc}
\usepackage{array}
\usepackage{placeins}

\newcommand{\benchname}{GameRecon-Bench}
\newcommand{\methodname}{ReconEvolve-rsi}

\newcommand{\blfootnote}[1]{%
  \begingroup
  \renewcommand\thefootnote{}\footnote{#1}%
  \addtocounter{footnote}{-1}%
  \endgroup
}

\definecolor{supplink}{HTML}{1A202C}
\definecolor{supplmuted}{HTML}{4A5568}
\definecolor{supplbg}{HTML}{F8FAFC}
\definecolor{supplborder}{HTML}{CBD5E1}
\definecolor{supplblue}{HTML}{2B5C8F}
\definecolor{supplorange}{HTML}{D07A3A}
\definecolor{supplpurple}{HTML}{7666A6}
\definecolor{supplteal}{HTML}{4E8F5B}
\definecolor{supplred}{HTML}{C0392B}
\definecolor{supplhi}{HTML}{FFF6E5}

\definecolor{ilBandA}{HTML}{FBF4F3}
\definecolor{ilBandB}{HTML}{F5DFDD}
\definecolor{ilBandC}{HTML}{EBC2BE}
\definecolor{ilBandD}{HTML}{DFA09A}
\definecolor{ilBandE}{HTML}{D27D75}

\definecolor{erBandA}{HTML}{F4F7FA}
\definecolor{erBandB}{HTML}{E1EAF3}
\definecolor{erBandC}{HTML}{C6D8EA}
\definecolor{erBandD}{HTML}{A4C1DE}
\definecolor{erBandE}{HTML}{82A9D0}

\newcommand{\hcell}[2]{{\setlength{\fboxsep}{1.6pt}\colorbox{#1}{\makebox[2.35em][r]{\textcolor{supplink}{#2}}}}}

\newcommand{\promptbox}[3]{%
  \noindent
  {\setlength{\fboxsep}{3.6pt}\setlength{\fboxrule}{0.65pt}%
  \fcolorbox{supplblue}{supplblue}{%
    \begin{minipage}{\dimexpr\textwidth-7.2pt-1.3pt\relax}
      \small\bfseries\color{white}#1:\enspace #2
    \end{minipage}%
  }}\par\nointerlineskip
  {\setlength{\fboxsep}{4.0pt}\setlength{\fboxrule}{0.65pt}%
  \fcolorbox{supplborder}{supplbg}{%
    \begin{minipage}{\dimexpr\textwidth-8pt-1.3pt\relax}
      \scriptsize\color{supplink}#3
    \end{minipage}%
  }}%
}

\newcommand{\algline}[3]{%
  \noindent\makebox[1.45em][r]{\scriptsize\textcolor{supplmuted}{#1}}\hspace{0.55em}%
  \parbox[t]{\dimexpr\columnwidth-2.1em\relax}{\raggedright #2\hfill{\scriptsize\textcolor{supplmuted}{#3}}}\par\vspace{1.1pt}%
}
\newcommand{\alglineplain}[2]{%
  \noindent\makebox[1.45em][r]{\scriptsize\textcolor{supplmuted}{#1}}\hspace{0.55em}%
  \parbox[t]{\dimexpr\columnwidth-2.1em\relax}{\raggedright #2}\par\vspace{1.1pt}%
}

%% file: sec/0_abstract.tex
\begin{abstract}
Games provide controllable microcosms of the real world, where reconstruction requires recovering visual appearance and the complex dynamics governing action-driven evolution.
We introduce \textbf{GameRecon-Bench}, a benchmark comprising 32 games implemented using browser-based technologies, Three.js, and Godot, where multimodal agents use a unified action--observation interface to explore reference games without source-code access and reconstruct offline-runnable replicas within a fixed time budget.
To assess reconstruction fidelity, we develop a function-aware evaluation framework based on game-specific semantic trees that organize runtime, visual, and source-code evidence into hierarchical functional criteria.
The framework systematically evaluates reconstruction quality along two complementary dimensions, \textit{Intrinsic Logic} and \textit{External Rendering}, while providing fine-grained, function-level feedback.
Evaluations across ten model--harness configurations reveal that reconstructing game progression and outcomes remains more challenging than session control and recovery, with mean scores of 47.50 and 60.03, respectively.
To address these limitations, we propose \textbf{ReconEvolve-rsi}, a recursive self-improvement framework that operates without updating model weights.
Through dual-loop optimization, it jointly evolves exploration and construction strategies and the mechanism that generates them.
On eight held-out games, ReconEvolve-rsi improves Intrinsic Logic and External Rendering scores by 17.62 and 31.45 points, respectively, over the initial agent, outperforming a time-matched control.
Together, GameRecon-Bench and ReconEvolve-rsi provide a systematic framework for evaluating and improving interactive world reconstruction, demonstrating that function-level feedback can drive improvements that generalize to unseen games.
\end{abstract}

%% file: sec/1_intro.tex
\begin{figure*}[t]
  \centering
  \includegraphics[width=\textwidth,height=0.4658078710\textwidth]{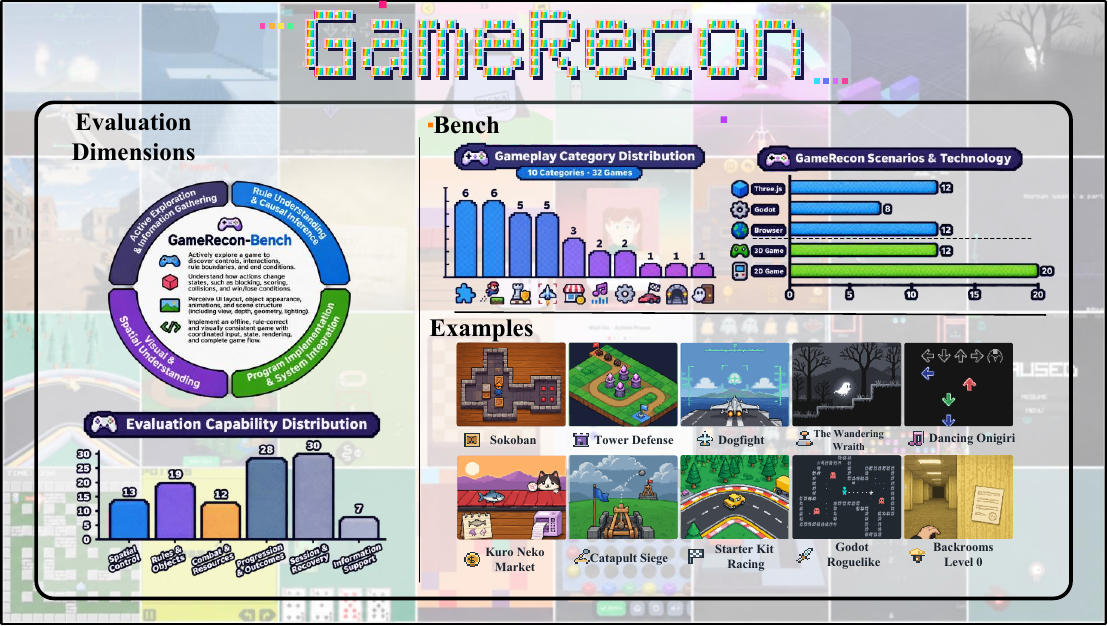}
  \caption{\textbf{Game coverage and representative environments of \benchname{}.}
    Left: reconstruction capabilities and game counts across six overlapping functional categories.
    Upper right: distributions of gameplay genres, implementation environments, and 2D/3D scenes across 32 games.
    Lower right: representative reference games illustrate the range of spatial layouts and interaction settings.}
  \label{fig:overview}
\end{figure*}

\section{Introduction}

Multimodal agents must not only perceive diverse environments and execute interactive tasks but also understand the underlying dynamics governing complex world evolution by inferring state transition rules from continuous visual observations and interaction feedback \cite{ha2018worldmodels,lecun2022path}. Games provide controllable microcosms of the real world, with explicit states, rules, and interaction mechanisms, making them ideal testbeds for studying agents' understanding of world dynamics \cite{hafner2022crafter,bellemare2013ale}. Reconstructing interactive worlds that follow the same underlying rules provides an operational means of assessing such understanding.

Existing evaluations remain insufficient for assessing agents' understanding of world dynamics. Traditional game-playing benchmarks, such as ALE and BALROG, measure decision-making through game scores and task completion, but do not require agents to recover and implement underlying mechanics as executable systems \cite{bellemare2013ale,machado2018ale,paglieri2025balrog}. World-model learning and prediction studies investigate environmental dynamics through active exploration, state prediction, and causal reasoning. However, inferring local rules or predicting individual states does not necessarily demonstrate the ability to reconstruct a complete and interactive world. Conversely, game development and generation benchmarks, including GameDevBench, GameCraft-Bench, and PlaytestArena, evaluate implementation from specifications, tutorials, or editing prompts, focusing on requirement fulfillment rather than inverse mechanism discovery \cite{chi2026gamedev,luo2026gamecraft,huang2026gamegeneration}. Thus, a fundamental question remains: can agents infer a reference world's underlying mechanisms solely through interaction and construct behaviorally and visually faithful playable replicas? Recent work such as GameReplica has explored black-box game replication, but primarily focuses on discrete Web puzzles and two-player board games \cite{qiao2026gamereplica}. Extending reconstruction evaluation to richer 2D and 3D environments requires addressing continuous spatial motion and collisions, timing-sensitive actions, and coupled resource dynamics and multi-stage progression. These gaps motivate a cross-engine benchmark for systematically evaluating agents' ability to infer and faithfully reconstruct dynamic interactive worlds.

To address this gap, we introduce \textbf{GameRecon-Bench} (Table~\ref{tab:benchmark-comparison}), an interactive world reconstruction benchmark comprising 32 games across Web, Three.js, and Godot, together with a unified cross-engine evaluation pipeline for integrating diverse games and standardizing agent assessment. GameRecon-Bench evaluates agents through black-box reconstruction, requiring them to infer a target world's underlying dynamics from interaction and reproduce them in executable, interactive environments.

Specifically, GameRecon-Bench hides the source code of reference games while providing partial rules and implementation requirements. Through unified tool-calling and observation interfaces, agents interact with reference games to obtain visual observations and publicly available structured states. Starting from an initial project, agents iteratively explore reference games, implement their inferred rules, execute their reconstructions, and inspect the resulting behavior, ultimately delivering offline-runnable games within a fixed time budget.
To assess reconstruction fidelity, we introduce two dimensions: {Intrinsic Logic} and {External Rendering}, measuring the reproduction of underlying mechanics and observable states, respectively. Game-specific semantic trees organize runtime, visual, and source-code evidence into hierarchical functional criteria, with each leaf jointly verified and scores aggregated by functional importance to enable fine-grained failure diagnosis.

Furthermore, GameRecon-Bench serves not only as an evaluation platform but also as a means of diagnosing agents' weaknesses in exploration, rule inference, and world construction. Our experiments reveal substantial limitations in existing agents' ability to reconstruct complex dynamic worlds, particularly in capturing long-horizon temporal causal relationships and spatial state representations. These failures also expose opportunities to improve agents' exploration and construction strategies. To transform reconstruction failures into transferable construction experience, we further propose \textbf{ReconEvolve-rsi}, a self-evolving framework with a fixed backbone model and two coupled optimization loops. It evolves exploration and construction strategies and their generation mechanisms, improving reconstruction of unseen worlds.

\begin{table*}[t]
  \centering
  \small
  \setlength{\tabcolsep}{4pt}
  \renewcommand{\arraystretch}{1.04}
  \caption{Comparison of game benchmarks and representative interactions.
    IL/ER denote Intrinsic Logic/External Rendering.}
  \label{tab:benchmark-comparison}
  \begin{tabular}{@{}>{\raggedright\arraybackslash}p{0.16\textwidth}
                    >{\raggedright\arraybackslash}p{0.41\textwidth}
                    >{\raggedright\arraybackslash}p{0.26\textwidth}
                    >{\raggedright\arraybackslash}p{0.12\textwidth}@{}}
    \toprule
    \textbf{Benchmark} & \textbf{Task and interactions}
      & \textbf{Evaluation} & \textbf{Environment} \\
    \midrule
    GameDevBench~\cite{chi2026gamedev}
      & Project editing: motion, collision, 2D/3D animation, UI
      & Engine behavior and property tests
      & Godot \\
    GameCraft-Bench~\cite{luo2026gamecraft}
      & Spec-driven generation: control, collision, economy, progression
      & Replay-based mechanics and visual assessment
      & Godot \\
    PlaytestArena~\cite{huang2026gamegeneration}
      & Spec-driven generation: mechanics, outcomes, progression
      & Playtesting behavioral pass rate
      & Web \\
    GameReplica~\cite{qiao2026gamereplica}
      & Black-box reconstruction: puzzles, turn-based boards, multistep planning
      & Rule/implementation consistency; visual fidelity
      & Web \\
    \midrule
    \textbf{\benchname{}}
      & Black-box reconstruction: spatial control, time-sensitive actions, coupled resources and progression
      & \textbf{Function-level IL/ER trees} (runtime, visual, code)
      & Web, Three.js, Godot \\
    \bottomrule
  \end{tabular}
\end{table*}

We evaluate 10 model--harness configurations across 32 games, yielding 320 experimental results. Our evaluation systematically analyzes the reconstruction capabilities and limitations of different agents. On games excluded from strategy optimization, ReconEvolve-rsi achieves improvements of {17.62} and {31.45} points over its initial counterpart in Intrinsic Logic and External Rendering, respectively, demonstrating the transferability of accumulated construction experience to unseen interactive worlds. Our contributions are summarized as follows:

\begin{itemize}
    \item \textbf{GameRecon-Bench.} We introduce a black-box reconstruction benchmark of 32 games across Web, Three.js, and Godot with a scalable construction pipeline for evaluating interactive world understanding.

    \item \textbf{Function-Aware Evaluation.} We design game-specific semantic trees integrating runtime, visual, and code evidence to evaluate \textit{Intrinsic Logic} and \textit{External Rendering} and diagnose capability bottlenecks across 10 systems.

    \item \textbf{ReconEvolve-rsi.} We propose a weight-free dual-loop framework that distills functional feedback into transferable exploration and construction strategies while refining their generator, with zero-shot gains on held-out games.
\end{itemize}

%% file: sec/2_related_work.tex
\section{Related Work}

\noindent\textbf{Multimodal agents.} Multimodal models support visual perception and reasoning \cite{liu2023llava,bai2023qwenvl,chen2024internvl,lu2024mathvista,yue2024mmmu}, which agents extend to interactive tasks through reasoning--action integration \cite{yao2023react}, web interaction \cite{zheng2024seeact,koh2024visualwebarena}, computer use \cite{xie2024osworld}, and harness-based context and tool management \cite{wang2026openhands,zhang2026harness,yang2024sweagent}. Successful interaction does not imply understanding of state transitions; \textbf{GameRecon} tests whether agents can reconstruct reference dynamics from black-box observations.

\noindent\textbf{World dynamics and game benchmarks.} Gameplay benchmarks such as ALE \cite{bellemare2013ale,machado2018ale} and BALROG \cite{paglieri2025balrog} assess dynamics understanding indirectly. Recent work probes mechanisms through queries, rule inference, and exploration (WorldTest \cite{warrier2026worldtest}, Agentic Automata Learning \cite{menaged2026automata}, AdaExploreBench \cite{wang2026adaexplore}) or constructs code world models (WorldCoder \cite{tang2024worldcoder}, GIF-MCTS \cite{dainese2024gifmcts}). GameDevBench \cite{chi2026gamedev}, GameCraft-Bench \cite{luo2026gamecraft}, and PlaytestArena/Play2Code \cite{huang2026gamegeneration} evaluate specification-driven development. GameReplica \cite{qiao2026gamereplica} instead studies black-box replication of Web puzzles and board games. \textbf{GameRecon-Bench} broadens this setting to continuous spatial control, time-sensitive actions, and coupled resource--progression systems across Web, Three.js, and Godot, evaluated through function-level IL/ER semantic trees (Table~\ref{tab:benchmark-comparison}).

\noindent\textbf{Self-evolving agents.} \cite{hu2025adas,zhang2026dgm,agrawal2026gepa,zhang2026ace} Reflexion \cite{shinn2023reflexion} uses verbal reflections, Voyager \cite{wang2023voyager} builds reusable skill libraries, and Mem2Evolve \cite{cheng2026mem2evolve} co-evolves memory and capability assets. MetaSkill-Evolve \cite{wang2026metaskill} recursively applies its improvement pipeline to task skills and meta-skills. \textbf{ReconEvolve-rsi} instead uses a fixed meta-improver to refine how the strategy improver updates transferable exploration, construction, and verification strategies from function-level training diagnostics and black-box validation feedback, while keeping executor model weights frozen.

%% file: sec/3_benchmark.tex
\section{\benchname{}}
\label{sec:benchmark}

\textbf{GameRecon-Bench} benchmarks interactive world reconstruction through black-box game tasks, coupling a scalable, reusable construction pipeline with function-aware evaluation along two complementary dimensions: \textit{Intrinsic Logic} (IL) and \textit{External Rendering} (ER).

\begin{figure*}[t]
  \centering
  \includegraphics[width=\textwidth,height=0.4416132755\textwidth]{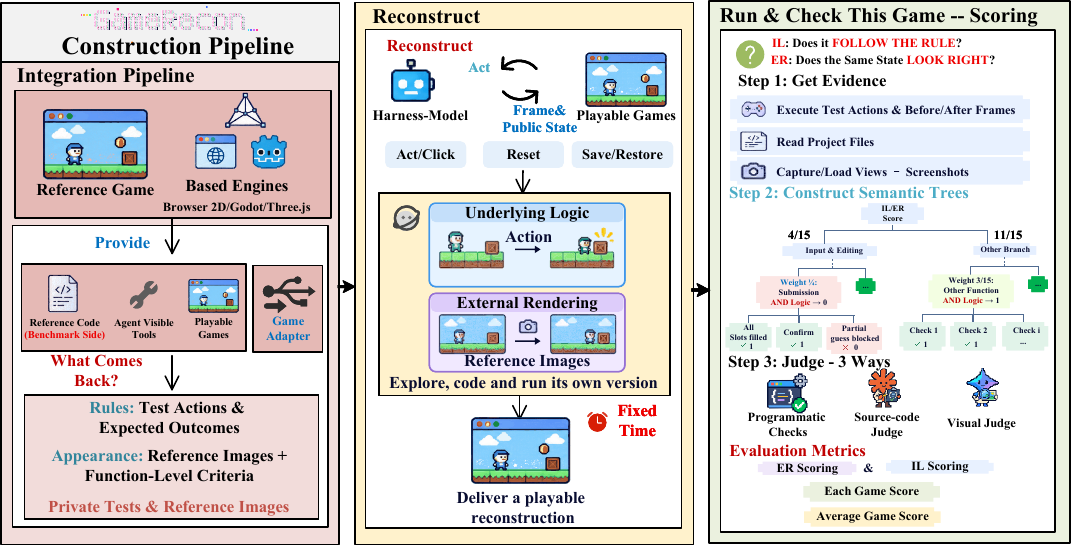}
  \caption{\textbf{\benchname{} construction, reconstruction, and evaluation workflow.}
    Left: reusable game adaptation and evaluation construction produce interactive reference environments, public task packages, and hidden evaluation suites.
    Middle: agents explore reference games through black-box interaction and construct playable replicas.
    Right: runtime, visual, and source-code evidence is aggregated through function-aware semantic trees to produce separate IL and ER scores.}
  \label{fig:construction-pipeline}
\end{figure*}

\subsection{Task Formulation}
\label{sec:task}

Given a reference game $g$, an agent must construct an offline-runnable, playable replica $\hat{g}$ reproducing its action-driven state evolution and external rendering. Each task provides a public package $\mathcal{P}_{g}$ (task descriptions, implementation requirements, available assets, and a starter project) alongside a unified action--observation interface $\mathcal{I}_{g}$ that returns only screenshots and game-specific public states, without access to reference source code or private evaluation suites. For an agent system $\mathcal{A}_{m,h}$ pairing model $m$ with harness $h$ under time budget $B$, reconstruction is formulated as $\hat{g} = \mathcal{A}_{m,h}(\mathcal{P}_{g}, \mathcal{I}_{g}; B)$. Under shared budget $B$, the agent freely interleaves exploration (selecting actions and resetting $g$ to revisit states), implementation, and runtime verification (cross-checking $\hat{g}$ against $g$), after which IL and ER separately score the submitted replica.

\subsection{Benchmark Construction Pipeline}
\label{sec:benchmark-pipeline}

Benchmark construction comprises two stages---\textit{game adaptation} and \textit{evaluation construction} (Fig.~\ref{fig:construction-pipeline}, left)---executed under human review by benchmark-side construction agents with stage-specific harnesses. Each harness bundles task specifications, operating procedures, tools, and reusable skills distilled from prior tasks to convert heterogeneous reference implementations into standardized game tasks and private evaluation suites.

\textbf{Game adaptation.} The adaptation harness wraps each reference game $g$ for offline local execution and bridges its native controls via a Model Context Protocol (MCP) interface $\mathcal{I}_{g}$ that supports resetting and returns action-conditioned frames and public states. Strict workspace isolation separates the reference runtime from the agent workspace to enforce black-box access, while public task materials are packaged into $\mathcal{P}_{g}$.

\textbf{Evaluation construction.} Combining public specifications, reference-code inspection, and interactive exploration, the evaluation harness formulates explicit IL and ER criteria. Exploration confirms scenario reachability and outcome observability, while reusable skills guide scenario selection, expected-outcome definition, and the capture of test action sequences and reference images. Criteria are organized into IL and ER semantic trees and implemented via programmatic, source-code, or visual judges.

\textbf{Verification and decoupled scaling.} All artifacts undergo human review alongside validation runs on both $g$ and the starter project to eliminate erroneous checks. Reusable harnesses and standardized task adapters allow game coverage and evaluated agent systems to scale independently.

\subsection{Function-Aware Evaluation}
\label{sec:evaluation}
\label{sec:feedback}
\label{sec:two-tests}

IL assesses action-driven state evolution and interaction rules, whereas ER assesses scene layout, object appearance, and UI presentation in corresponding game states. We organize criteria into two game-specific semantic trees, $\mathcal{T}_{g}^{\mathrm{IL}}$ and $\mathcal{T}_{g}^{\mathrm{ER}}$ (Fig.~\ref{fig:construction-pipeline}, right), where internal nodes group related modules and leaves represent minimal semantic units.

\label{sec:semantic-units}
\label{sec:evidence}
\textbf{Multi-evidence judging and conjunctive gating.} Given replica $\hat{g}$, the evaluator collects runtime, visual, and source-code evidence---executing test actions, capturing views, and inspecting files---to score each criterion $r$ as $y_{r} \in \{0,1\}$. Each leaf unit $u$ requires all criteria $\mathcal{R}_{u}$ to pass jointly, preventing spurious credit for degenerate implementations: e.g., \textit{wall collision} requires joint evidence that the character moves forward, reaches the wall, and halts under continued input, rather than crediting an immobile character. Independent targets form separate leaves.

\label{sec:aggregation}
\textbf{Hierarchical weighting and aggregation.} Tree nodes are assigned fixed \textit{core}, \textit{supporting}, or \textit{auxiliary} weights $w(v) \in \{3, 2, 1\}$. From $b(\mathrm{root}) = 1$, each node recursively inherits its parent's share proportional to sibling weights:
\begin{equation}
  b(v) = b(\mathrm{pa}(v))
    \frac{w(v)}{\sum_{c \in \mathrm{ch}(\mathrm{pa}(v))} w(c)},
  \label{eq:semantic-budget}
\end{equation}
where $\mathrm{pa}(v)$ and $\mathrm{ch}(\cdot)$ denote parent and children, yielding normalized leaf shares $\sum_{u \in \mathrm{leaves}} b(u) = 1$. The game score along dimension $d \in \{\mathrm{IL}, \mathrm{ER}\}$ is:
\begin{equation}
  S_{g}^{d}(\hat{g}) =
    100 \sum_{u \in \mathrm{leaves}(\mathcal{T}_{g}^{d})}
      b(u) \prod_{r \in \mathcal{R}_{u}} y_{r},
  \label{eq:semantic-score}
\end{equation}
combining intra-unit conjunctive gating with inter-unit partial credit. We report macro-averaged IL and ER separately while retaining unit-level outcomes and supporting evidence for fine-grained functional diagnosis.

\subsection{Benchmark Composition and Coverage}
\label{sec:collection}

\textbf{GameRecon-Bench} comprises 32 games across 10 genres---e.g., puzzle, platforming, tower defense, flight, racing, and rhythm---spanning native Web (12), Three.js (12), and Godot (8) across 2D interfaces (20) and 3D scenes (12), with discrete manipulation, continuous spatial motion, and time- or action-driven progression (Fig.~\ref{fig:overview}).

\begin{figure}[t]
  \centering
  \includegraphics[width=\linewidth]{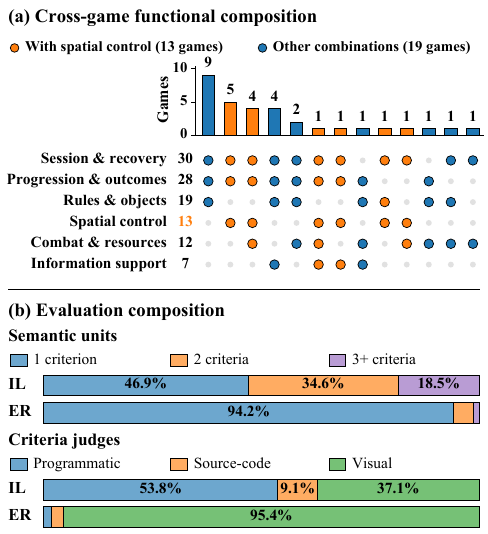}
  \caption{\textbf{Functional composition and evaluation coverage.} \textbf{(a)} Co-occurrence combinations and marginal game counts of the six functional categories across 32 games. \textbf{(b)} Distribution of conjunctive criteria per semantic unit (\textit{top}) and judge modalities across criteria (\textit{bottom}) for IL and ER.}
  \label{fig:composition}
\end{figure}

\textbf{Functional composition across games.} We group IL modules into six functional categories: \textit{spatial control} (motion and viewpoint), \textit{rules \& objects}, \textit{combat \& resources}, \textit{progression \& outcomes}, \textit{session \& recovery}, and \textit{information support}. Across 13 distinct combinations (Fig.~\ref{fig:composition}(a)), each game couples 2--5 categories (3.4 on average; 31/32 require $\ge 3$). Among the 13 spatial-control games, for example, 11 also require progression and outcomes and 6 involve combat and resources, providing a unified taxonomy for cross-game analysis (Sec.~\ref{sec:benchmark-evaluation}).

\textbf{Function-level evaluation coverage.} Evaluation spans 862 leaf units (535 IL, 327 ER) backed by 798 and 350 criteria (1,148 total; Fig.~\ref{fig:composition}(b)). Notably, 284 IL units (53.1\%) enforce conjunctive gating over $\ge 2$ criteria (34.6\% with 2, 18.5\% with $3+$). IL integrates programmatic (53.8\%), visual (37.1\%), and source-code (9.1\%) judging; ER mainly relies on visual judging (95.4\%).

%% file: sec/4_benchmark_results.tex
\section{Benchmark Evaluation}
\label{sec:benchmark-evaluation}

We evaluate current agent systems on \textbf{GameRecon-Bench} to characterize overall IL and ER fidelity, their empirical relationship, and recurring capability-level bottlenecks.

\subsection{Experimental Setup}
\label{sec:experimental-setup}

We evaluate 10 model--harness systems $\mathcal{A}_{m,h}$ across 7 harnesses on \textbf{GameRecon-Bench} (Table~\ref{tab:benchmark-main}). Each system reconstructs all 32 games (320 replicas) given identical $\mathcal{P}_{g}$, black-box access $\mathcal{I}_{g}$, and budget $B = 60\text{ min}$ (Sec.~\ref{sec:task}).

Following Sec.~\ref{sec:evaluation}, we report macro-averaged IL and ER scores ($0\text{--}100$) across all 32 games; alongside programmatic checks, Gemini 3.1 Pro Preview judges visual evidence against reference images and rubrics, while Claude Opus 5.5 judges source-code evidence against task specifications. For each functional category (Sec.~\ref{sec:collection}), we compute within-game scores ($0\text{--}100$) using normalized leaf weights $b(u)$, then average equally across applicable games.

\subsection{Overall Fidelity and IL--ER Complementarity}
\label{sec:benchmark-results}

Table~\ref{tab:benchmark-main} reveals wide disparities across systems: DeepSeek Flash leads in both IL (82.70) and ER (73.81), yet 10-system means reach only 53.57 IL and 39.57 ER, leaving room for improving both mechanics and visual fidelity.

\begin{figure}[t]
  \centering
  \includegraphics[width=\linewidth,height=0.5931692532\linewidth]{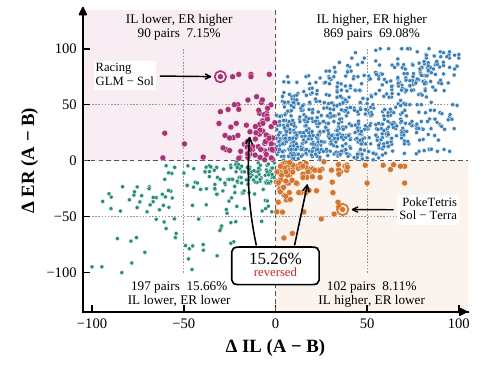}
  \caption{\textbf{Within-game pairwise score differences between IL and ER.}
    Each point represents the score difference between two systems on the same game.
    192 of 1,258 comparisons (15.26\%) fall into the discordant
    magenta and orange quadrants, demonstrating frequent rank reversals between the two dimensions.}
  \label{fig:il-er-quadrants}
\end{figure}

Despite strong system-level correlation (Pearson $r = 0.925$), within-game rankings frequently diverge (Fig.~\ref{fig:il-er-quadrants}): among 1,258 tie-free pairwise comparisons on the same game, 192 (15.26\%) fall into the discordant quadrants where higher IL coincides with lower ER. Stronger rule recovery thus does not guarantee faithful rendering, supporting separate, complementary IL and ER scores.

\begin{table*}[t]
  \centering
  \small
  \setlength{\tabcolsep}{3.5pt}
  \renewcommand{\arraystretch}{1.12}
  \caption{\textbf{Overall reconstruction fidelity and function-level recovery.}
    Overall IL and ER are macro-averaged across all 32 games; functional IL averages normalized within-game category scores equally over games containing that category.}
  \label{tab:benchmark-main}
  \begin{tabular*}{\textwidth}{@{\extracolsep{\fill}}llrrrrrrrr@{}}
    \toprule
    & & \multicolumn{2}{c}{\colorbox{blue!5}{\strut Overall}} & \multicolumn{6}{c}{Functional IL $\uparrow$} \\
    \cmidrule(lr){3-4} \cmidrule(lr){5-10}
    Model & Agent Harness & IL $\uparrow$ & ER $\uparrow$
      & \shortstack{Spatial\\control}
      & \shortstack{Rules \&\\objects}
      & \shortstack{Combat \&\\resources}
      & \shortstack{Progression \&\\outcomes}
      & \shortstack{Session \&\\recovery}
      & \shortstack{Information\\support} \\
    \midrule
    DeepSeek Flash & dsh & \textbf{82.70} & \textbf{73.81} & \textbf{79.50} & \underline{77.95} & \underline{79.93} & \textbf{80.24} & \textbf{91.40} & \textbf{78.57} \\
    Opus 5 & Claude Code & \underline{74.70} & \underline{67.48} & \underline{65.96} & 74.30 & \textbf{83.04} & \underline{71.10} & \underline{81.64} & \underline{71.43} \\
    Sonnet 5 & Claude Code & 67.90 & 46.12 & 57.61 & \textbf{77.96} & 62.99 & 59.17 & 74.82 & 64.29 \\
    GLM 5.3 Flash & zcode & 61.68 & 48.18 & 57.44 & 57.61 & 55.56 & 58.76 & 70.85 & \underline{71.43} \\
    Sol & Codex & 56.18 & 32.37 & 47.37 & 65.62 & 56.05 & 44.99 & 61.39 & 57.14 \\
    MiniMax M3 & MiniMax Code & 50.88 & 27.95 & 55.65 & 57.98 & 45.81 & 45.58 & 55.77 & 64.29 \\
    Terra & Codex & 46.96 & 28.38 & 38.75 & 51.34 & 47.27 & 36.73 & 59.51 & 50.00 \\
    Luna & Codex & 34.53 & 26.23 & 23.22 & 38.67 & 31.65 & 24.49 & 42.64 & 57.14 \\
    Gemini 3.1 Pro & Gemini CLI & 33.95 & 23.08 & 22.37 & 48.93 & 29.17 & 30.77 & 33.90 & 28.57 \\
    Kimi K3 & Kimi Code & 26.21 & 22.10 & 16.01 & 34.59 & 22.08 & 23.15 & 28.42 & 28.57 \\
    \midrule
    Average & --- & 53.57 & 39.57 & 46.39 & 58.49 & 51.36 & 47.50 & 60.03 & 57.14 \\
    \bottomrule
  \end{tabular*}
\end{table*}

\subsection{Diagnostic Analysis of Functional Bottlenecks}
\label{sec:functional-diagnosis}

Capability scores in Table~\ref{tab:benchmark-main} expose two recurring bottlenecks. \textbf{Spatial state coupling.} \textit{Spatial control} records the lowest category mean (46.39), and the 13 games involving it also exhibit lower overall IL and ER than the remaining games. Reconstruction requires accurate pose updates and subsequent interactions consistent with the evolving continuous spatial state. \textbf{Sustained progression and outcomes.} \textit{Progression \& outcomes} consistently trail \textit{session \& recovery} (47.50 vs.\ 60.03 overall): across the 26 games evaluating both, all 10 systems exhibit this deficit (10.40 points lower on average), reflecting the difficulty of sustaining multi-stage evolution and exact terminal triggers beyond surface start/pause/reset operations. Overcoming both bottlenecks requires systematically probing deep state transitions and verifying multi-step behavioral consequences, motivating \textbf{ReconEvolve-rsi} (Sec.~\ref{sec:method}).

%% file: sec/5_method.tex
\section{\methodname{}}
\label{sec:method}

\begin{figure*}[t]
  \centering
  \includegraphics[width=\textwidth,height=0.61084221\textwidth]{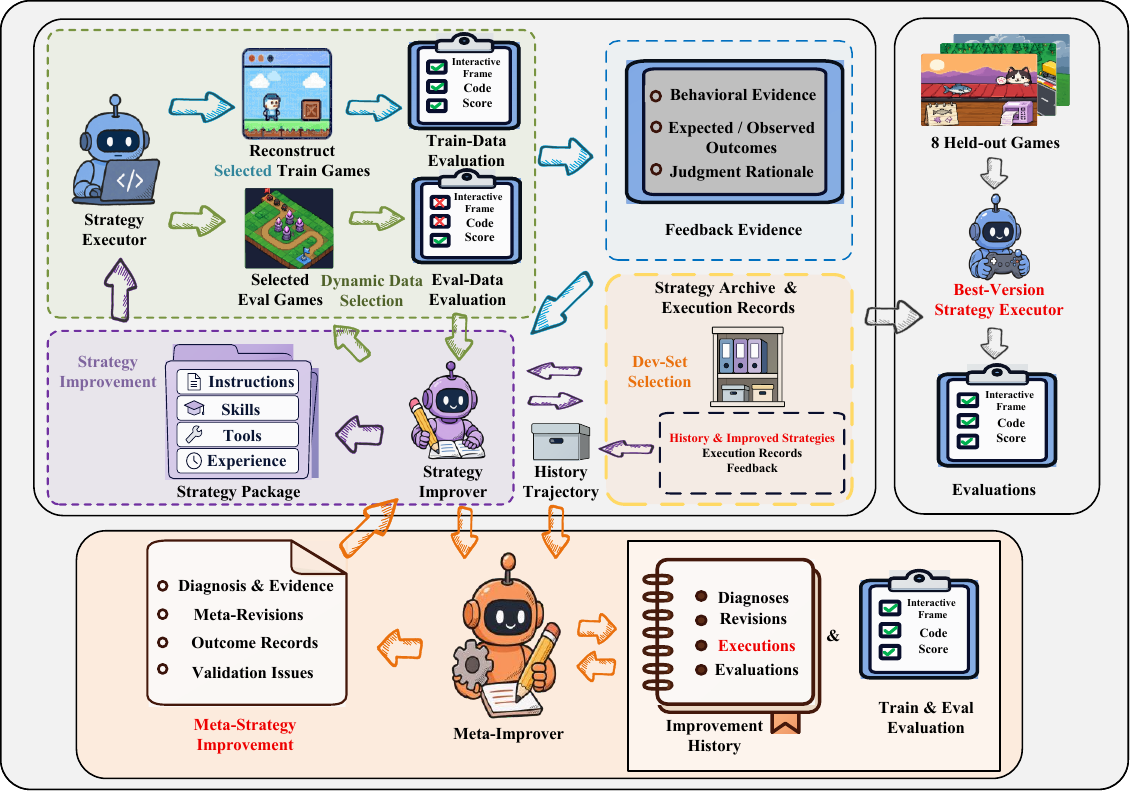}
  \caption{\textbf{Dual-loop ReconEvolve-rsi framework.} Inner-loop $U_{\psi}$ evolves frozen-weight $H$'s strategy $\phi$ from training diagnostics and anonymized validation summaries, while outer-loop $M$ refines $\psi$ using extended context $\mathcal{Z}_{t}$ before zero-shot transfer to held-out games.}
  \label{fig:rsi-workflow}
\end{figure*}

To address the bottlenecks in Sec.~\ref{sec:functional-diagnosis}, we propose \textbf{ReconEvolve-rsi}, a weight-free recursive self-improvement framework (Fig.~\ref{fig:rsi-workflow}). Operating over a diagnostic training split $\mathcal{G}_{\mathrm{train}}$ and a black-box validation split $\mathcal{G}_{\mathrm{val}}$ returning only anonymized summaries, it couples two loops: an inner-loop improver $U$ (governed by procedure $\psi$) iteratively revises executor $H$'s strategy $\phi$, while an outer-loop meta-improver $M$ audits evolutionary trajectories to refine $\psi$. With frozen executor weights, validation-selected strategies transfer zero-shot to held-out games $\mathcal{G}_{\mathrm{test}}$.

\subsection{Evolvable Reconstruction Strategies}
\label{sec:strategy}

We formalize procedural priors for reconstruction as an evolvable strategy package $\phi$ specifying how the agent prioritizes exploratory scenarios, maps observations to code rules, and verifies multi-step state transitions. Instantiated via four editable carriers---\textit{instructions}, \textit{reusable skills}, \textit{auxiliary tools}, and \textit{accumulated experience} (Fig.~\ref{fig:rsi-workflow}, bottom left)---$\phi$ allows effective practices to compound across tasks. Following Sec.~\ref{sec:task} with frozen backbone weights $m$, the $\phi$-parameterized executor $H$ ($\phi_{0}$ for the initial baseline) reconstructs game $g$ as
\begin{equation}
  \hat{g} = H(\mathcal{P}_{g}, \mathcal{I}_{g}; \phi, B).
  \label{eq:executor-reconstruction}
\end{equation}
 Within an episode, $\phi$ is fixed while $H$ grounds these procedures in $\mathcal{P}_{g}$ and live observations from $\mathcal{I}_{g}$; on unseen games, $H$ starts from each starter project and reuses $\phi$ under black-box access without evaluation feedback.

\subsection{Strategy-Level Improvement}
\label{sec:improver}

We initialize the archive and history from $\phi_{0}$'s traces, replicas, and functional evaluations on $\mathcal{G}_{\mathrm{train}}$. Having full access to training materials, reference code, and evaluation specs---plus interactive reference probing and replica replay---improver $U$ links functional failures to gaps in exploration, rule synthesis, or runtime verification.

At round $t$, given accumulated training records $\mathcal{D}_{t-1}^{\mathrm{train}}$, prior anonymized validation summaries $\mathcal{V}_{<t}$, and current procedure $\psi_{t}$, $U$ selects an archived parent $\phi_{t}^{\mathrm{parent}}$, synthesizes a revised strategy $\phi_{t}$, and dynamically selects a training subset $\mathcal{G}_{t}^{\mathrm{train}} \subset \mathcal{G}_{\mathrm{train}}$:
\begin{equation}
  (\phi_{t}, \mathcal{G}_{t}^{\mathrm{train}})
    = U_{\psi_{t}}\!\left(\phi_{t}^{\mathrm{parent}}, \mathcal{D}_{t-1}^{\mathrm{train}}, \mathcal{V}_{<t}\right).
  \label{eq:strategy-update}
\end{equation}
Executor $H$ then reconstructs $\mathcal{G}_{t}^{\mathrm{train}}$ under $\phi_{t}$, appending the new traces, replicas, and evaluations to $\mathcal{D}_{t}^{\mathrm{train}}$ and archiving $\phi_{t}$. Every $n$ rounds, $U$ nominates archived candidates for evaluation on $\mathcal{G}_{\mathrm{val}}$, receiving only anonymized scalar summaries (aggregate and anonymized per-game IL, ER, and balanced scores) while game identities, source code, and detailed evidence remain hidden from $U$. Pairing white-box training diagnostics with black-box validation signals curbs training-specific overfitting and guides parent selection, game sampling, and refinement.

\subsection{Meta-Level Improvement}
\label{sec:meta-improver}

Mirroring the four-carrier structure of $\phi$, we represent $U$'s diagnostic and strategy-generation procedure as an editable meta-strategy package $\psi$ (instructions, analytical skills, tools, and experience). At scheduled meta-update steps, a fixed meta-improver $M$ updates
\begin{equation}
  \psi_{t+1} = M(\psi_{t}, \mathcal{Z}_{t})
  \label{eq:meta-update}
\end{equation}
 using an extended context $\mathcal{Z}_{t}$ whose contents depend on the setting and may include $U$'s diagnostic and revision trajectories, prior meta-strategies, training records, or available validation feedback. Correlating proposed edits with downstream outcomes, $M$ audits whether diagnoses are grounded in behavioral evidence, whether $H$ adopts the revised procedures, and which deficits or overfitting patterns recur, refining how $U$ curates evidence, reproduces failures, and structures $\phi$. Fixed until the next meta-update, $\psi_{t+1}$ governs inner-loop updates, establishing dual-loop recursive improvement over $\phi$ and its generator $\psi$.

\noindent\textbf{Strategy selection and zero-shot transfer.}
\label{sec:selection}
After evolution, strategies are selected from validated archive candidates via validation IL, ER, and balanced performance on $\mathcal{G}_{\mathrm{val}}$, then frozen and deployed zero-shot via the same frozen-weight executor $H$ onto held-out games $\mathcal{G}_{\mathrm{test}}$.

%% file: sec/6_experiments.tex
\section{Evaluating Recursive Self-Improvement}
\label{sec:experiments}

With executor weights frozen, we evaluate \textbf{ReconEvolve-rsi} on zero-shot transfer to held-out games, evolutionary dynamics, and ablations of runtime and meta-updates.

\subsection{Experimental Setup}
\label{sec:rsi-setup}

\noindent\textbf{Splits, agents, and schedule.} We partition the 32 games into 16 training ($\mathcal{G}_{\mathrm{train}}$), 8 validation ($\mathcal{G}_{\mathrm{val}}$), and 8 held-out test ($\mathcal{G}_{\mathrm{test}}$) games, each split covering all three environments and both 2D and 3D settings. Executor $H$ runs frozen-weight Sol via Codex, a mid-ranking configuration in Table~\ref{tab:benchmark-main} ($H_{0}$ denotes the standard-prompt baseline $\phi_{0}$), while $U$ and $M$ run Claude Opus 5.5 via Claude Code. Each reconstruction follows Sec.~\ref{sec:experimental-setup} with budget $B = 60\text{ min}$. Evolution runs $T = 8$ inner-loop rounds ($|\mathcal{G}_{t}^{\mathrm{train}}| = 4$, sampling without replacement in each 4-round pass over $\mathcal{G}_{\mathrm{train}}$), with validation every $n = 4$ rounds (up to 2 unvalidated candidates) and outer-loop meta-updates every $n_{M} = 3$ rounds. $\mathcal{Z}_t$ comprises $U$'s historical trajectories, archived strategy and meta-strategy packages, training records, and anonymized validation summaries returned by that step.

\noindent\textbf{Strategy selection and protocol.} From validated candidates, we select top executors by mean validation IL ($H_{\mathrm{IL}}$), ER ($H_{\mathrm{ER}}$), and balanced score
\begin{equation}
  S_{\mathrm{bal}}(\phi) = \frac{1}{|\mathcal{G}_{\mathrm{val}}|}
    \sum_{g \in \mathcal{G}_{\mathrm{val}}}
    \sqrt{\mathrm{IL}_{g}(\phi)\,\mathrm{ER}_{g}(\phi)}.
  \label{eq:balanced-selection}
\end{equation}
 On $\mathcal{G}_{\mathrm{val}}$, IL selects round 4 ($H_{\mathrm{IL}}$), whereas ER and $S_{\mathrm{bal}}$ select round 2 ($H_{\mathrm{ER}} = H_{\mathrm{bal}}$). We evaluate frozen $H_{\mathrm{IL}}$ and $H_{\mathrm{bal}}$ with $H_{0}$ on $\mathcal{G}_{\mathrm{test}}$ under the same per-task time budget, without invoking $U$ or $M$ at test time; ablations use $\mathcal{G}_{\mathrm{val}}$.

\subsection{Cross-Game Transfer}
\label{sec:rsi-results}

On the 8 held-out games $\mathcal{G}_{\mathrm{test}}$, evolved strategies yield large zero-shot gains with identical frozen weights (Table~\ref{tab:rsi-transfer}): over $H_{0}$, $H_{\mathrm{IL}}$ gains $\mathbf{+17.62}$ IL and $\mathbf{+31.45}$ ER points, and $H_{\mathrm{bal}}$ gains $+16.23$ and $+19.46$. Notably, $H_{\mathrm{IL}}$ surpasses DeepSeek Flash---the top baseline in Sec.~\ref{sec:benchmark-results}---in both metrics, with $H_{\mathrm{bal}}$ also exceeding it in IL. Per-game gains span Web, Three.js, and Godot: $H_{\mathrm{IL}}$ improves ER on all 8/8 games and IL on 5/8, while $H_{\mathrm{bal}}$ improves IL and ER on 6 games each, supporting cross-game transfer.

\textbf{Functional recovery.} Under the category metric in Sec.~\ref{sec:experimental-setup}, $H_{\mathrm{IL}}$ improves \textit{progression \& outcomes} by $\mathbf{+37.97}$ points (6/7 applicable games), \textit{session \& recovery} by $+23.62$, and \textit{spatial control} by $+11.86$ over $H_{0}$, directly remediating the multi-stage progression and spatial control bottlenecks diagnosed in Sec.~\ref{sec:functional-diagnosis}.

\begin{table}[t]
  \centering
  \small
  \setlength{\tabcolsep}{6pt}
  \caption{\textbf{Zero-shot transfer on 8 held-out games ($\mathcal{G}_{\mathrm{test}}$).} RSI variants use the frozen Sol backbone $H_{0}$ (gains in parentheses).}
  \label{tab:rsi-transfer}
  \begin{tabular}{lcc}
    \toprule
    System / Strategy & IL $\uparrow$ & ER $\uparrow$ \\
    \midrule
    DeepSeek Flash (dsh) & 81.20 & \underline{63.76} \\
    \midrule
    Base executor $H_{0}$ & 66.89 & 33.93 \\
    \textbf{ReconEvolve-rsi} ($H_{\mathrm{bal}}$) & \underline{83.11} {\scriptsize (+16.23)} & 53.39 {\scriptsize (+19.46)} \\
    \textbf{ReconEvolve-rsi} ($H_{\mathrm{IL}}$) & \textbf{84.51} {\scriptsize (+17.62)} & \textbf{65.38} {\scriptsize (+31.45)} \\
    \bottomrule
  \end{tabular}
\end{table}

\subsection{Evolutionary Dynamics}
\label{sec:strategy-evolution}

On $\mathcal{G}_{\mathrm{train}}$, mean paired improvements over $H_{0}$ across completed game evaluations in each round remain positive across all 8 rounds ($+15.39$ to $+72.42$ IL; $+18.12$ to $+77.21$ ER). On the fixed split $\mathcal{G}_{\mathrm{val}}$, mean IL climbs from 53.48 ($\phi_{0}$) to 84.13 at round 4 ($\phi_{4}$), and ER rises from 30.13 to 73.53 at round 2 ($\phi_{2}$). While later rounds explore specialized edits, $\phi_{4}$ and $\phi_{2}$ retain peak validation IL and ER/balanced scores through the final checkpoint (yielding $H_{\mathrm{IL}}$ and $H_{\mathrm{bal}}$), illustrating how inner-loop exploration and validation-guided archiving jointly safeguard generalizable strategies against non-monotonic drift. Qualitatively, evolved $\phi$ includes multi-step state-boundary probing and matched-action comparisons of reference and replica frames and public states. Updates to $\psi$ instruct $U$ to verify failure diagnoses through replay and distill game-specific findings into reusable reconstruction procedures.

\subsection{Controlled Ablation Studies}
\label{sec:ablations}

\textbf{Gains beyond time-matched execution.} Baseline $H_{0}$ terminates early, using only 14.79\% of the 60-minute budget on average (Table~\ref{tab:rsi-ablation}(a)). To isolate procedural gains from runtime duration, we build a time-matched control $H_{0}\text{-Time}$ that adds generic time-management prompts and resumes early-stopped runs until 100\% budget utilization. $H_{0}\text{-Time}$ reaches 77.88 IL and 60.60 ER on $\mathcal{G}_{\mathrm{val}}$, yet at identical 100\% utilization, $H_{\mathrm{IL}}$ still outperforms it by $+6.25$ IL and $+9.30$ ER points, and $H_{\mathrm{bal}}$ by $+6.03$ and $+12.93$, confirming algorithmic gains beyond longer execution.

\textbf{Impact of meta-level updates.} At the first meta-update ($t = 3$), holding fixed parent $\phi_{3}$ (56.16 IL, 56.25 ER) and 3-round history $\mathcal{D}_{3}^{\mathrm{train}}$, we compare one-step revisions from un-updated $U_{0}$ ($\psi_{0}$) versus meta-updated $U_{1}$ ($\psi_{1}$) on $\mathcal{G}_{\mathrm{val}}$ (Table~\ref{tab:rsi-ablation}(b)). $U_{1}$'s strategy $\phi_{4}$ reaches 84.13 IL and 69.90 ER, outperforming the $U_{0}$ branch by $+5.97$ IL and $+3.80$ ER points and validating dual-loop evolution of $\psi$.

\begin{table}[t]
  \centering
  \small
  \setlength{\tabcolsep}{5.5pt}
  \caption{\textbf{Controlled ablations across 8 validation games ($\mathcal{G}_{\mathrm{val}}$).} (a) Time-matched execution vs.\ evolved strategies. (b) One-step branches from shared $\phi_{3}$ and $\mathcal{D}_{3}^{\mathrm{train}}$.}
  \label{tab:rsi-ablation}
  \begin{tabular}{lccc}
    \toprule
    Configuration & Time used (\%) & IL $\uparrow$ & ER $\uparrow$ \\
    \midrule
    \multicolumn{4}{l}{\textbf{(a) Time-matched execution}} \\
    \midrule
    Base executor $H_{0}$          & 14.79  & 53.48 & 30.13 \\
    Time-matched $H_{0}\text{-Time}$ & 100.00 & 77.88 & 60.60 \\
    \textbf{ReconEvolve-rsi} ($H_{\mathrm{bal}}$) & 100.00 & \underline{83.91} & \textbf{73.53} \\
    \textbf{ReconEvolve-rsi} ($H_{\mathrm{IL}}$)  & 100.00 & \textbf{84.13} & \underline{69.90} \\
    \midrule
    \multicolumn{4}{l}{\textbf{(b) Meta-level updates}} \\
    \midrule
    \multicolumn{2}{l}{Parent strategy $\phi_{3}$}                   & 56.16 & 56.25 \\
    \multicolumn{2}{l}{Revision generated by un-updated $U_{0}$ ($\psi_{0}$)} & 78.16 & 66.10 \\
    \multicolumn{2}{l}{Revision generated by meta-updated $U_{1}$ ($\psi_{1}$)} & \textbf{84.13} & \textbf{69.90} \\
    \bottomrule
  \end{tabular}
\end{table}

%% file: sec/7_conclusion.tex
\section{Conclusion}
\label{sec:conclusion}

We presented \textbf{GameRecon} to benchmark and advance interactive world reconstruction via black-box game tasks. \textbf{GameRecon-Bench} pairs a scalable pipeline with semantic-tree evaluation across 32 games in \textit{Intrinsic Logic} (IL) and \textit{External Rendering} (ER), exposing bottlenecks in spatial coupling and sustained progression across 10 systems. With frozen weights, \textbf{ReconEvolve-rsi} uses functional feedback via dual-loop optimization to evolve strategies and their generator, yielding zero-shot gains on held-out games over a time-matched control. Extending this offline paradigm to multiplayer, open-ended, and audio-visual worlds remains promising future work.

%% file: sec/9_appendix.tex
\setcounter{table}{0}
\setcounter{figure}{0}
\renewcommand{\thetable}{S\arabic{table}}
\renewcommand{\theHtable}{S\arabic{table}}
\renewcommand{\thefigure}{S\arabic{figure}}
\renewcommand{\theHfigure}{S\arabic{figure}}
\setcounter{dbltopnumber}{1}
\setcounter{topnumber}{2}
\setcounter{bottomnumber}{2}
\setcounter{totalnumber}{4}
\renewcommand{\topfraction}{0.97}
\renewcommand{\bottomfraction}{0.97}
\renewcommand{\dbltopfraction}{0.95}
\renewcommand{\textfraction}{0.03}
\renewcommand{\floatpagefraction}{0.85}
\renewcommand{\dblfloatpagefraction}{0.85}
\setlength{\textfloatsep}{12pt plus 2pt minus 2pt}
\setlength{\dbltextfloatsep}{12pt plus 2pt minus 2pt}

\noindent
{\setlength{\fboxsep}{5.5pt}\setlength{\fboxrule}{0.65pt}%
\fcolorbox{supplblue}{supplbg}{%
\begin{minipage}{\dimexpr\columnwidth-11pt-1.3pt\relax}
\footnotesize\textbf{\textcolor{supplblue}{Overview of Supplementary Material}}\par\vspace{3pt}
\scriptsize\color{supplink}
This document provides complete task specifications, evaluation protocols, per-game empirical matrices, qualitative cross-model and cross-game diagnostics, dual-loop evolutionary traces, and judge reliability specifications supporting the main paper:
\begin{itemize}[leftmargin=1.35em,itemsep=1.5pt,topsep=2.5pt,parsep=0pt]
  \item \textbf{Appendix~\ref{sec:app-a} (Benchmark Tasks \& Isolation; Sec.~\ref{sec:task}--\ref{sec:benchmark-pipeline}, \ref{sec:collection}):} Complete 32-game inventory (\textbf{Tab.~\ref{tab:s1-games}}), black-box Target MCP interface (\textbf{Tab.~\ref{tab:s2-mcp}}), sandbox boundary, and five-step verification pipeline (\textbf{Fig.~\ref{fig:s1-construction}}).
  \item \textbf{Appendix~\ref{sec:app-b} (Function-Aware Evaluation; Sec.~\ref{sec:evaluation}--\ref{sec:collection}):} Six functional category boundaries (\textbf{Tab.~\ref{tab:s3-categories}}), $32\times 6$ unit-density heatmap (\textbf{Fig.~\ref{fig:s2-coverage}}), worked \emph{Mastermind} tree scoring (\textbf{Fig.~\ref{fig:s3-mastermind}}), and three-family judge protocols (Appendix~\ref{sec:app-b3}).
  \item \textbf{Appendix~\ref{sec:app-c} (Benchmark Results, Cost \& Diagnostics; Sec.~\ref{sec:experimental-setup}--\ref{sec:functional-diagnosis}):} Evaluated systems \& token/cost efficiency (\textbf{Tab.~\ref{tab:s4-systems-cost}}, \textbf{Fig.~\ref{fig:s13-cost-pareto}a}), $32\times 10$ IL/ER matrices (\textbf{Tab.~\ref{tab:s6a-matrix}}--\textbf{\ref{tab:s6b-matrix}}), score distributions \& execution outcomes (\textbf{Fig.~\ref{fig:s4-distributions}}), within-game (\textbf{Fig.~\ref{fig:s5-reversals}}) and cross-game (\textbf{Fig.~\ref{fig:s6-cross-game-reversals}}) polarity reversals, plus functional bottlenecks (\textbf{Fig.~\ref{fig:s7-bottlenecks}}) and spatial-control cases (\textbf{Fig.~\ref{fig:s8-spatial-cases}}).
  \item \textbf{Appendix~\ref{sec:app-d} (Dual-Loop Method \& Revisions; Sec.~\ref{sec:strategy}--\ref{sec:meta-improver}):} Generalized \methodname{} pseudocode (\textbf{Alg.~1}), role visibility contract (\textbf{Tab.~\ref{tab:s9-visibility}}), four-carrier architecture, and \emph{Sky Isles} delayed-replay trace (\textbf{Fig.~\ref{fig:s9-sky-isles}}).
  \item \textbf{Appendix~\ref{sec:app-e} (Evolution, Transfer, Ablations \& Cost; Sec.~\ref{sec:rsi-setup}--\ref{sec:ablations}):} Eight-round trajectory \& offline API cost (\textbf{Fig.~\ref{fig:s10-evolution}}), per-game held-out transfer (\textbf{Tab.~\ref{tab:s11-test8}}, \textbf{Fig.~\ref{fig:s11-transfer}}), runtime and meta-loop ablations (\textbf{Fig.~\ref{fig:s12-ablations}}), and per-game reconstruction cost \& held-out shift (\textbf{Tab.~\ref{tab:s4-systems-cost}}, \textbf{Fig.~\ref{fig:s13-cost-pareto}b}).
  \item \textbf{Appendix~\ref{sec:app-f} (Model Judges \& Prompts; Sec.~\ref{sec:benchmark-pipeline}--\ref{sec:evaluation}, \ref{sec:benchmark-evaluation}--\ref{sec:experiments}):} Stratified blind human--judge agreement (\textbf{Tab.~\ref{tab:s13-human-blind}}) and executor/judge prompt templates (\textbf{Prompt Boxes~F.1--F.2}).
\end{itemize}
\end{minipage}}}
\vspace{6pt}

\section{Games and Black-Box Task Construction}
\label{sec:app-a}

\subsection{Complete 32-Game Inventory and Stratified Split}
\label{sec:app-a1}

\benchname{} comprises 32 interactive games spanning three representative execution stacks---12 Native Web (HTML5 Canvas / DOM / SVG), 12 Three.js 3D browser scenes, and 8 Godot 4 engine projects---covering 20 2D and 12 3D worlds across 10 gameplay genres (Tab.~\ref{tab:s1-games}). Every game is converted from a playable project into a self-contained offline task with deterministic reset semantics, fixed viewport geometry, and decoupled evaluation trees ($\mathcal{T}_g^{\mathrm{IL}}, \mathcal{T}_g^{\mathrm{ER}}$) totaling 862 semantic leaf units (535 IL, 327 ER) and 1,148 atomic criteria (798 IL, 350 ER). To support leak-free recursive self-improvement in Sec.~\ref{sec:method}--\ref{sec:experiments} while preserving representative coverage, we partition the 32 games in an exact $2{:}1{:}1$ ratio into $\mathcal{G}_{\mathrm{train}}$ (16 games), $\mathcal{G}_{\mathrm{val}}$ (8 games), and $\mathcal{G}_{\mathrm{test}}$ (8 games), strictly balancing environments and dimensionality across splits ($6/3/3$ Native Web, $6/3/3$ Three.js, and $4/2/2$ Godot).

\begin{table*}[t]
\centering
\caption{\textbf{Complete inventory of the 32 games in \benchname{} across the stratified $2{:}1{:}1$ splits.} Functional category tags: \textbf{SC} = Spatial Control, \textbf{RO} = Rules \& Objects, \textbf{CR} = Combat \& Resources, \textbf{PO} = Progression \& Outcomes, \textbf{SR} = Session \& Recovery, \textbf{IS} = Information Support. \textbf{U / C} denotes semantic leaf units / atomic criteria.}
\label{tab:s1-games}
\scriptsize
\setlength{\tabcolsep}{5.6pt}
\renewcommand{\arraystretch}{1.05}
\begin{tabular}{@{}llllrrr@{}}
\toprule
\textbf{Game} & \textbf{Environment (Dim.)} & \textbf{Genre} & \textbf{Coupled Categories} & \textbf{IL (U / C)} & \textbf{ER (U / C)} & \textbf{Total (U / C)} \\
\midrule
\multicolumn{7}{@{}l}{\textcolor{supplblue}{\textit{Training Split $\mathcal{G}_{\mathrm{train}}$ (16 games: 6 Native Web, 6 Three.js, 4 Godot; 10 2D, 6 3D)}}} \\
\midrule
Kuro Neko Market & Native Web / Canvas 2D (2D) & Simulation \& Mgmt. & RO, PO, SR, IS & 15 / 18 & 9 / 9 & 24 / 27 \\
Radius Raid & Native Web / Canvas 2D (2D) & Shooter \& Artillery & SC, CR, PO, SR & 22 / 35 & 9 / 11 & 31 / 46 \\
Sokoban & Native Web / Canvas 2D (2D) & Puzzle & RO, PO, SR & 32 / 50 & 17 / 17 & 49 / 67 \\
The Last Pawn & Native Web / DOM/SVG (2D) & Board \& Card & RO, PO, SR & 24 / 30 & 7 / 7 & 31 / 37 \\
Tindeath & Native Web / DOM/SVG (2D) & Simulation \& Mgmt. & RO, PO, SR, IS & 9 / 13 & 6 / 6 & 15 / 19 \\
Tiny Yurts & Native Web / DOM/SVG (2D) & Simulation \& Mgmt. & RO, PO, SR & 19 / 23 & 5 / 5 & 24 / 28 \\
Dogfight & Three.js (3D) & Flight & SC, CR, PO, SR & 9 / 17 & 7 / 7 & 16 / 24 \\
Games FPS & Three.js (3D) & Shooter \& Artillery & SC, RO, SR & 16 / 22 & 10 / 11 & 26 / 33 \\
Mastermind & Three.js (3D) & Puzzle & RO, PO, SR, IS & 19 / 37 & 13 / 14 & 32 / 51 \\
Sky Isles & Three.js (3D) & Platforming & SC, PO, SR & 17 / 20 & 11 / 11 & 28 / 31 \\
Stack Tower & Three.js (3D) & Arcade \& Survival & RO, PO, SR & 17 / 23 & 8 / 8 & 25 / 31 \\
Tower Defense & Three.js (3D) & Tower Defense & RO, CR, PO, SR & 31 / 56 & 13 / 16 & 44 / 72 \\
Dodge the Creeps & Godot 4 (2D) & Arcade \& Survival & SC, PO, SR & 12 / 12 & 13 / 13 & 25 / 25 \\
PokeTetris & Godot 4 (2D) & Puzzle & RO, CR, PO & 19 / 28 & 12 / 14 & 31 / 42 \\
Qrawl & Godot 4 (2D) & Rhythm & RO, CR, PO, SR & 13 / 21 & 15 / 15 & 28 / 36 \\
Roguelike & Godot 4 (2D) & Arcade \& Survival & RO, CR, PO, IS & 12 / 13 & 6 / 6 & 18 / 19 \\
\textit{Train Subtotal (16 games)} & & & & \textit{286 / 418} & \textit{161 / 170} & \textit{447 / 588} \\
\midrule
\multicolumn{7}{@{}l}{\textcolor{supplblue}{\textit{Validation Split $\mathcal{G}_{\mathrm{val}}$ (8 games: 3 Native Web, 3 Three.js, 2 Godot; 5 2D, 3 3D)}}} \\
\midrule
Norman the Necromancer & Native Web / Canvas 2D (2D) & Tower Defense & SC, CR, PO, SR & 19 / 28 & 11 / 13 & 30 / 41 \\
Wall Go & Native Web / DOM/SVG (2D) & Board \& Card & RO, PO, SR, IS & 17 / 21 & 9 / 9 & 26 / 30 \\
Wandering Wraith & Native Web / Canvas 2D (2D) & Platforming & SC, PO, SR & 14 / 30 & 10 / 11 & 24 / 41 \\
Claude of Duty & Three.js (3D) & Shooter \& Artillery & SC, CR, SR & 18 / 23 & 12 / 12 & 30 / 35 \\
Starter Kit Racing & Three.js (3D) & Racing & SC, PO, SR & 12 / 20 & 10 / 12 & 22 / 32 \\
Unb1ok & Three.js (3D) & Puzzle & RO, PO, SR & 32 / 59 & 8 / 10 & 40 / 69 \\
Bomberman & Godot 4 (2D) & Arcade \& Survival & CR, SR & 15 / 25 & 13 / 13 & 28 / 38 \\
Match-3 & Godot 4 (2D) & Puzzle & RO, PO, SR & 14 / 23 & 8 / 13 & 22 / 36 \\
\textit{Val Subtotal (8 games)} & & & & \textit{141 / 229} & \textit{81 / 93} & \textit{222 / 322} \\
\midrule
\multicolumn{7}{@{}l}{\textcolor{supplblue}{\textit{Held-Out Test Split $\mathcal{G}_{\mathrm{test}}$ (8 games: 3 Native Web, 3 Three.js, 2 Godot; 5 2D, 3 3D)}}} \\
\midrule
Black Cat Squadron & Native Web / Canvas 2D (2D) & Flight & SC, CR, PO, SR, IS & 11 / 22 & 15 / 15 & 26 / 37 \\
Dancing Onigiri & Native Web / DOM/SVG (2D) & Rhythm & RO, PO, SR & 17 / 18 & 13 / 13 & 30 / 31 \\
Packabunchas & Native Web / Canvas 2D (2D) & Puzzle & RO, PO, SR & 14 / 22 & 13 / 13 & 27 / 35 \\
Backrooms & Three.js (3D) & Arcade \& Survival & SC, PO, SR, IS & 13 / 16 & 7 / 7 & 20 / 23 \\
Catapult Siege & Three.js (3D) & Shooter \& Artillery & SC, CR, PO, SR & 16 / 17 & 12 / 12 & 28 / 29 \\
CubeRun & Three.js (3D) & Arcade \& Survival & SC, PO, SR & 9 / 14 & 7 / 7 & 16 / 21 \\
Snake & Godot 4 (2D) & Arcade \& Survival & RO, CR, SR & 18 / 26 & 9 / 11 & 27 / 37 \\
Veneno & Godot 4 (2D) & Board \& Card & RO, PO, SR & 10 / 16 & 9 / 9 & 19 / 25 \\
\textit{Test Subtotal (8 games)} & & & & \textit{108 / 151} & \textit{85 / 87} & \textit{193 / 238} \\
\midrule
\textbf{Benchmark Total (32 games)} & \multicolumn{3}{l}{\textbf{12 Native Web, 12 Three.js, 8 Godot / 20 2D, 12 3D / 10 genres}} & \textbf{535 / 798} & \textbf{327 / 350} & \textbf{862 / 1148} \\
\bottomrule
\end{tabular}
\end{table*}
\begin{figure*}[t]
\centering
\includegraphics[width=\textwidth]{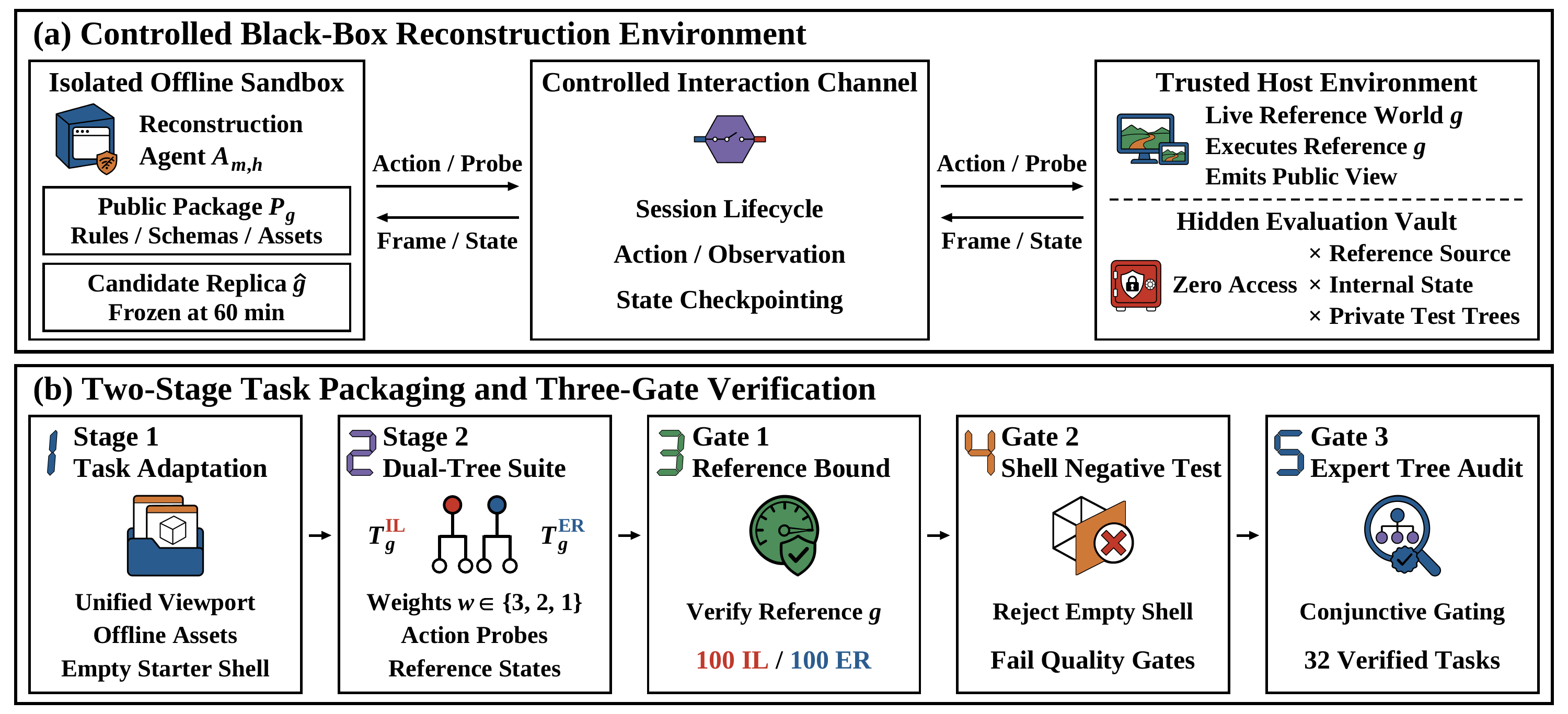}
\caption{\textbf{Black-box reconstruction environment and five-step verification pipeline in \benchname{}.} \textbf{(a)} Isolated offline sandbox mediating interaction between reconstruction agent $\mathcal{A}_{m,h}$ and live reference world $g$ strictly through rendered frames and schema-declared public state. \textbf{(b)} Two-stage task packaging and dual-tree construction ($\mathcal{T}_g^{\mathrm{IL}}, \mathcal{T}_g^{\mathrm{ER}}$), guarded by Reference Bound, Shell Negative Test, and Expert Tree Audit gates.}
\label{fig:s1-construction}
\end{figure*}

\begin{table}[!tb]
\centering
\caption{\textbf{Unified eight-tool Target MCP interaction contract and observation boundary.} Agents probe the live reference world $g$ exclusively through these eight operations; undeclared engine internals, reference source code, and private evaluation suites remain inaccessible.}
\label{tab:s2-mcp}
\scriptsize
\setlength{\tabcolsep}{2.8pt}
\renewcommand{\arraystretch}{0.88}
\begin{tabular}{@{}l>{\raggedright\arraybackslash}p{4.38cm}@{}}
\toprule
\textbf{Interaction Tool} & \textbf{Operational Semantics \& Boundary} \\
\midrule
\texttt{target\_session\_create} & Launches an isolated host-side instance of $g$ at fixed contract resolution; source path and launch flags remain hidden. \\
\texttt{target\_session\_close} & Terminates the active session and releases host display resources. \\
\texttt{target\_reset} & Restores $g$ to its deterministic initial state (fixed PRNG seed, cleared timers, initial stage and HUD). \\
\texttt{target\_observe} & Returns only player-visible HUD readouts declared in \texttt{public\_state}; hidden secrets (\eg, puzzle codes, spawn tables, physics internals) are stripped. \\
\texttt{target\_step} & Executes schema-validated human-equivalent keyboard, mouse, pointer-lock, or wait inputs and advances $g$ in real time. \\
\texttt{target\_save\_checkpoint} & Snapshots the live interactive state on the host for multi-branch exploration without exposing internal state payloads. \\
\texttt{target\_restore\_checkpoint} & Rolls the active session back to a saved checkpoint so alternative action branches can be compared from identical states. \\
\texttt{target\_capture\_frame} & Captures a lossless PNG of the current rendered viewport without advancing simulation inputs. \\
\bottomrule
\end{tabular}
\end{table}

\subsection{Black-Box Sandbox and Observation Boundary}
\label{sec:app-a2}

Unlike open-code replication, static screenshot-to-code, or short-horizon prompt-to-game benchmarks, \benchname{} enforces a strict runtime black-box boundary between the reconstruction agent and the reference implementation $g$ (Fig.~\ref{fig:s1-construction}a). Each trial executes inside an unprivileged isolated sandbox with strict filesystem path allowlisting and zero outbound internet connectivity. Within this boundary, the agent receives read-only access to the standardized public package $\mathcal{P}_g$ and read--write access exclusively to its candidate workspace $\hat{g}$ and local scratch storage, preventing retrieval of upstream repositories, external libraries, or online walkthroughs.

Interaction with the reference world occurs solely through an inter-process Model Context Protocol (MCP) channel exposing the eight operations in Tab.~\ref{tab:s2-mcp}. Returning only rendered frames and player-visible HUD readouts declared in $\mathcal{P}_g$ while withholding latent world state, this boundary forces agents to infer transition laws, timing constants, and spatial geometry through active probing and visual inspection.

\subsection{Public Task Package and Three-Gate Verification}
\label{sec:app-a3}

As summarized in Fig.~\ref{fig:s1-construction}b, each public task package $\mathcal{P}_g$ bundles: (i) a unified execution contract locking viewport resolution, offline launch command, reset bindings, and required technology stack; (ii) player-facing gameplay rules, control mappings, and action/observation schemas; (iii) bundled media assets and local runtime libraries (\eg, local Three.js builds, sprites, fonts, and audio) so visual deficits reflect world reconstruction rather than missing media; and (iv) an empty runnable starter shell containing zero gameplay rules or scene layout.

Every onboarded task passes three sequential verification gates prior to inclusion:
\begin{enumerate}[leftmargin=1.5em,itemsep=2pt,topsep=3pt]
  \item \textbf{Gate 1 (Reference Upper-Bound):} Executing the private evaluation suite on the hidden reference world $g$ must achieve $100.0$ IL and $100.0$ ER across all compliance, behavioral, and visual criteria, eliminating false-negative assertions and brittle timing windows.
  \item \textbf{Gate 2 (Shell Negative-Control \& Non-Degeneracy):} Executing the identical suite on the empty starter shell must yield zero gameplay and visual credit. To prevent blank or static screens from trivially satisfying self-comparison checks (\eg, ``board remains unchanged when an illegal move is attempted''), such checks require non-trivial pixel variance and verify that the game has entered an active play state rather than remaining on the starter shell.
  \item \textbf{Gate 3 (Human Expert Tree Audit):} Domain experts audit both semantic trees ($\mathcal{T}_g^{\mathrm{IL}}, \mathcal{T}_g^{\mathrm{ER}}$), verify hierarchical weights $w(v) \in \{3,2,1\}$ and conjunctive leaf groupings, and replace pixel-fragile comparisons with rubric-grounded semantic judgments so alternative valid implementations are never penalized for benign rendering differences.
\end{enumerate}

\section{Function-Aware Evaluation and Scoring}
\label{sec:app-b}

\subsection{Functional Category Taxonomy and Per-Game Coverage}
\label{sec:app-b1}

\begin{figure*}[t]
\centering
\includegraphics[width=\textwidth]{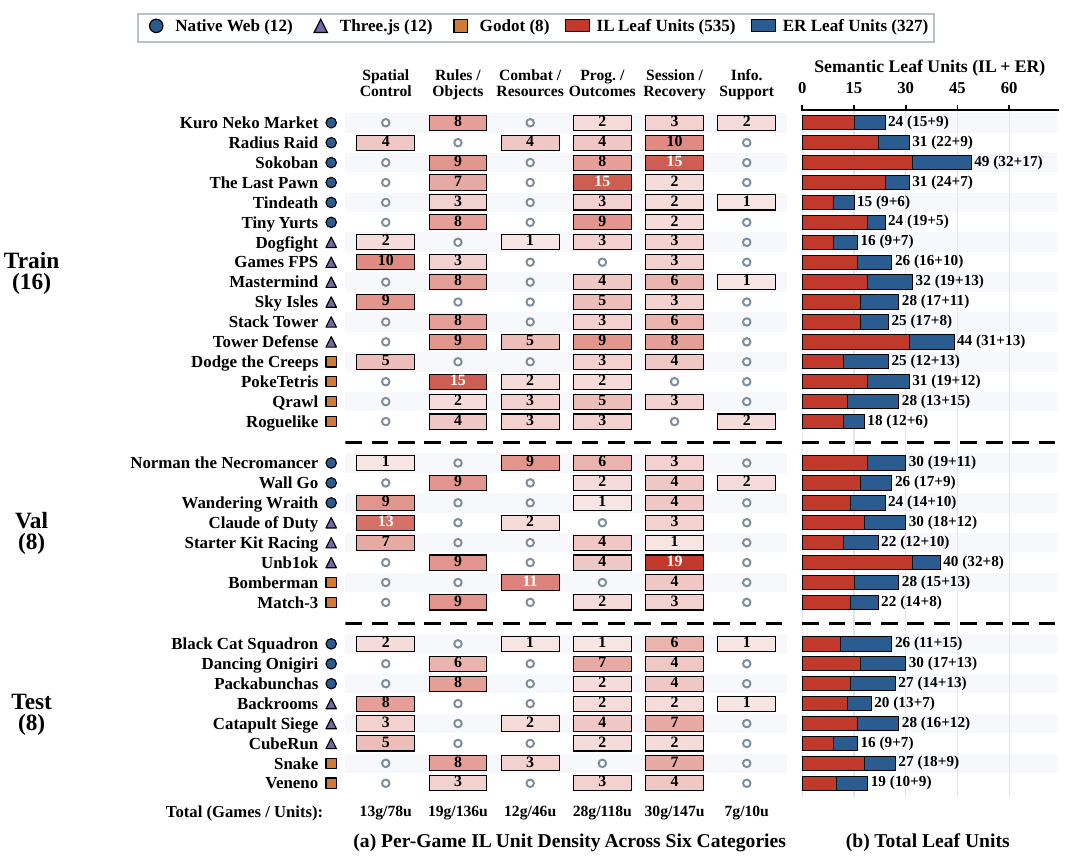}
\caption{\textbf{Per-game semantic evaluation density across all 32 games.} \textbf{(a)} Zero-suppressed count matrix of Intrinsic Logic (IL, red) semantic leaf units across the six functional categories (hollow circles mark structural zeros; dashed lines separate $16/8/8$ splits; left markers indicate runtime environment). \textbf{(b)} Total semantic leaf units per game decomposed into IL ($535$, red) and ER ($327$, blue) leaves.}
\label{fig:s2-coverage}
\end{figure*}

\begin{table}[!tb]
\centering
\caption{\textbf{Operational definitions and boundary rules of the six Intrinsic Logic (IL) functional categories.} Every top-level capability module in $\mathcal{T}_g^{\mathrm{IL}}$ maps to its primary category for cross-game diagnostic analysis (Sec.~\ref{sec:collection}, \ref{sec:functional-diagnosis}, \ref{sec:rsi-results}).}
\label{tab:s3-categories}
\scriptsize
\setlength{\tabcolsep}{2.8pt}
\renewcommand{\arraystretch}{0.82}
\begin{tabular}{@{}>{\raggedright\arraybackslash}p{1.58cm}>{\raggedright\arraybackslash}p{3.12cm}>{\raggedright\arraybackslash}p{3.12cm}@{}}
\toprule
\textbf{Category} & \textbf{Operational Scope} & \textbf{Disambiguating Boundary} \\
\midrule
\textbf{Spatial Control (SC)} & Continuous 2D/3D locomotion, camera yaw/pitch under pointer lock, jumping/gliding physics, vehicle steering, and wall collision clamping. & State evolution depends on continuous coordinates, velocity vectors, or 3D view frustums rather than discrete grid indices. \\
\textbf{Rules \& Objects (RO)} & Discrete board/grid transition laws, tile matching or pushing, turn legality, object placement/clearing, and deterministic puzzle rules. & Covers local rule enforcement within a turn or board state; multi-stage advancement or terminal outcomes belong to \textbf{PO}. \\
\textbf{Combat \& Resources (CR)} & Projectile firing, hitboxes and damage resolution, enemy AI targeting, health/ammo depletion, and currency/shop economy updates. & Captures tactical entity interaction and resource exchange within active waves, distinct from stage-clear transitions. \\
\textbf{Progression \& Outcomes (PO)} & Multi-round or multi-level advancement, wave spawns, sustained score/combo accumulation, and win/loss/game-over triggers. & Requires multi-step state coherence toward terminal or next-stage transitions; immediate reset/menu control belongs to \textbf{SR}. \\
\textbf{Session \& Recovery (SR)} & Startup-to-playable flow, mode/difficulty selection, pause/resume freezing, mid-action or post-game reset, and clean state re-initialization. & Tests lifecycle control and clean cancellation of active timers/overlays without requiring long-horizon play success. \\
\textbf{Information Support (IS)} & Non-gameplay help/rules modals, tutorial hint overlays, and auxiliary informational toggles without mutating core gameplay state. & Restricted to read-only informational overlays; core HUD counters tied to scoring or rounds belong to their governing mechanic. \\
\bottomrule
\end{tabular}
\end{table}

To diagnose \emph{which} interactive capabilities fail beneath aggregate scores, every capability module in $\mathcal{T}_g^{\mathrm{IL}}$ maps to one of the six functional categories in Tab.~\ref{tab:s3-categories}; particularly important for Sec.~\ref{sec:functional-diagnosis} is the boundary between \emph{Session \& Recovery} (SR; immediate start, pause, and clean-reset lifecycle control) and \emph{Progression \& Outcomes} (PO; multi-step state coherence across waves, stage clears, and terminal win/loss triggers). Figure~\ref{fig:s2-coverage} visualizes the per-game density across all 32 games: each game couples $2$--$5$ functional categories (mean $3.4$, median $3.0$, with $31/32$ requiring $\ge 3$) and $26.9$ semantic leaf units on average (median $26.5$), spanning compact arcade loops (\eg, \emph{Tindeath}, 15 leaves; \emph{Dogfight} and \emph{CubeRun}, 16 leaves) up to multi-system puzzle and strategy worlds (\eg, \emph{Tower Defense}, 44 leaves; \emph{Sokoban}, 49 leaves).

\subsection{Worked Semantic Tree Scoring: \emph{Mastermind}}
\label{sec:app-b2}

\begin{figure*}[t]
\centering
\includegraphics[width=\textwidth]{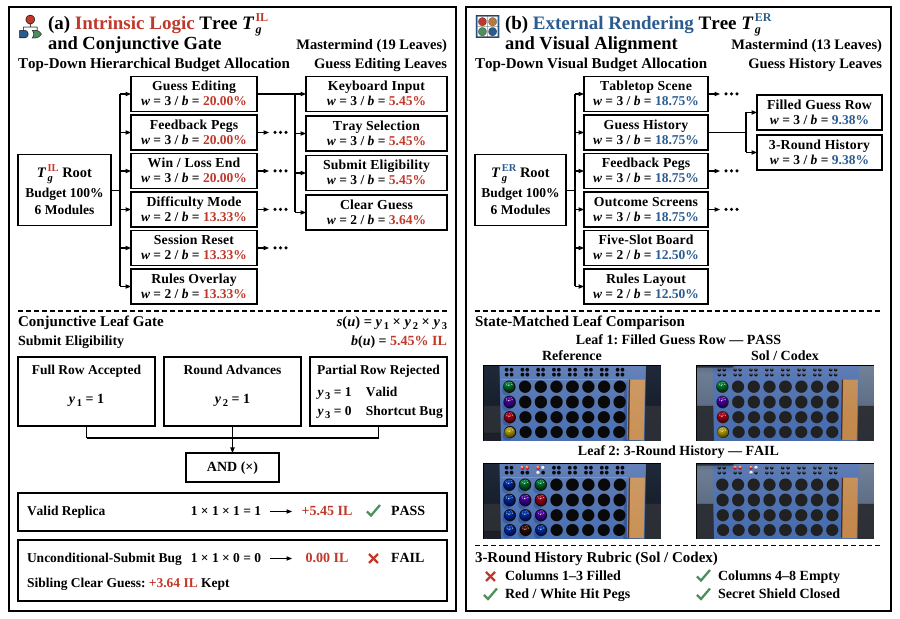}
\caption{\textbf{Worked semantic tree scoring on \emph{Mastermind} (Three.js 3D).} Both trees display all six top-level capability modules while fully expanding one representative module into its semantic leaves ($\cdots$ marks omitted child leaves on non-leaf modules; modules without $\cdots$ are direct single-leaf units). \textbf{(a)} Top-down IL budget allocation $b(u)$ and conjunctive leaf gate $s(u)=\prod_{r \in \mathcal{R}_u} y_r$ inside \emph{Guess Editing}. \textbf{(b)} Hierarchical ER tree expanding \emph{Guess History} alongside state-matched \texttt{Sol / Codex} leaf comparisons (\emph{Filled Guess Row}: pass; \emph{3-Round History}: fail).}
\label{fig:s3-mastermind}
\end{figure*}

Figure~\ref{fig:s3-mastermind} illustrates how Eqs.~(\ref{eq:semantic-budget})--(\ref{eq:semantic-score}) in the main paper convert heterogeneous low-level checks into balanced, shortcut-resistant capability scores on \emph{Mastermind} (32 semantic leaves, 51 atomic criteria). At the first level of $\mathcal{T}_g^{\mathrm{IL}}$ (19 leaves, 37 criteria), three core gameplay modules (\emph{Guess Editing}, \emph{Feedback Pegs}, \emph{Win / Loss End}) carry weight $w=3$ and three supporting modules (\emph{Difficulty Mode}, \emph{Session Reset}, \emph{Rules Overlay}) carry weight $w=2$ ($\sum w = 15$), assigning $3/15 = 20.00\%$ budget to each core module and $2/15 = 13.33\%$ to each supporting module. Within \emph{Guess Editing} ($20.00\%$), three core leaves ($w=3$) and one supporting leaf ($w=2$, $\sum w = 11$) receive $5.45\%$ ($20\% \times 3/11$) and $3.64\%$ ($20\% \times 2/11$) of the total IL score, respectively---preventing modules with many auxiliary checks from crowding out compact but essential rules.

Crucially, each leaf $u \in \mathrm{leaves}(\mathcal{T}_g^d)$ aggregates its attached criteria conjunctively via $s(u) = \prod_{r \in \mathcal{R}_u} y_r \in \{0,1\}$. In \emph{Submit Eligibility} ($b(u) = 5.45\%$, Fig.~\ref{fig:s3-mastermind}a), two positive criteria verify that filling all four slots enables submission and advances to the next round ($y_1=1, y_2=1$), whereas a negative guard ($y_3$) verifies that pressing submit on a partially filled row is rejected. A defective replica that unconditionally accepts submission would trivially satisfy $y_1$ and $y_2$ under flat averaging, inflating its score by two-thirds; under conjunctive leaf gating, failing $y_3$ ($y_3=0$) zeros out the entire \emph{Submit Eligibility} leaf ($1 \times 1 \times 0 = 0$), while independent sibling capabilities such as \emph{Clear Guess} ($+3.64$ IL) still earn full credit when implemented correctly. Symmetrically on $\mathcal{T}_g^{\mathrm{ER}}$ (13 leaves, Fig.~\ref{fig:s3-mastermind}b), \emph{Guess History} ($b=18.75\%$) expands into \emph{Filled Guess Row} and \emph{3-Round History} ($9.38\%$ each): \texttt{Sol / Codex} renders the four colored spheres in Column~1 faithfully on Round~1 to pass \emph{Filled Guess Row}, yet after three submitted guesses its top red/white hit pegs update while all twelve prior guess spheres in Columns~1--3 disappear into empty holes---violating \emph{Columns 1--3 Filled} (\texttt{FAIL}) despite satisfying the other three visual checks (\texttt{PASS}), which zeros out \emph{3-Round History} while preserving sibling leaf credit. Across the entire benchmark, $53.1\%$ of IL leaves ($284/535$) bundle $2$--$7$ conjunctive criteria ($185$ with $2$, $72$ with $3$, $20$ with $4$, and $7$ with $5$--$7$ criteria), whereas $94.2\%$ of ER leaves ($308/327$) evaluate focused single-rubric visual states.

\subsection{Judge Modalities and Failure Attribution}
\label{sec:app-b3}

\begin{table*}[t]
\centering
\caption{\textbf{Model identifiers, harness/strategy configurations, active runtime, token volume, per-game API cost, and mean IL/ER scores across the 10 evaluated systems and \methodname{} executors.} All runs share the identical black-box Target MCP interface and 60-minute per-game budget, with costs computed under official public API list prices; middle and bottom blocks report per-game token usage and cost of frozen executor $H(\cdot;\phi)$ on $\mathcal{G}_{\mathrm{val}}$ and $\mathcal{G}_{\mathrm{test}}$ (Sec.~\ref{sec:method}--\ref{sec:experiments}, Appendix~\ref{sec:app-d}--\ref{sec:app-e}; offline evolution cost is summarized in Appendix~\ref{sec:app-e1}).}
\label{tab:s4-systems-cost}
\scriptsize
\setlength{\tabcolsep}{6.2pt}
\renewcommand{\arraystretch}{1.01}
\begin{tabular}{@{}llrrrr@{}}
\toprule
\textbf{Model ID} & \textbf{Harness / Strategy} & \textbf{Work (Mean / Med.\ min)} & \textbf{Total Tok.} & \textbf{Cost / Game (Mean / Med.)} & \textbf{Mean IL / ER} \\
\midrule
\multicolumn{6}{@{}l}{\textcolor{supplblue}{\textit{10 Off-the-Shelf Baseline Systems Across All 32 Games (320 Reconstructions)}}} \\
\midrule
\texttt{deepseek-flash} & dsh & 41.6 / 42.7 & 34.02M & \$0.62 / \$0.60 & 82.70 / 73.81 \\
\texttt{claude-opus-5} & Claude Code & 53.8 / 60.0 & 9.26M & \$15.75 / \$15.73 & 74.70 / 67.48 \\
\texttt{claude-sonnet-5} & Claude Code & 24.8 / 24.3 & 9.46M & \$4.03 / \$4.02 & 67.90 / 46.12 \\
\texttt{glm-5.3-flash} & zcode & 52.3 / 60.0 & 12.46M & \$0.53 / \$0.46 & 61.68 / 48.18 \\
\texttt{gpt-5.6-sol} & Codex & 9.7 / 9.1 & 0.85M & \$2.16 / \$1.68 & 56.18 / 32.37 \\
\texttt{MiniMax-M3} & MiniMax Code & 42.4 / 40.7 & 18.04M & \$1.35 / \$1.24 & 50.88 / 27.95 \\
\texttt{gpt-5.6-terra} & Codex & 7.4 / 5.8 & 0.57M & \$0.48 / \$0.41 & 46.96 / 28.38 \\
\texttt{gpt-5.6-luna} & Codex & 6.5 / 6.1 & 0.56M & \$0.08 / \$0.07 & 34.53 / 26.23 \\
\texttt{gemini-3.1-pro-preview} & Gemini CLI & 25.8 / 22.3 & 1.18M & \$2.42 / \$1.92 & 33.95 / 23.08 \\
\texttt{kimi-k3} & Kimi Code & 58.9 / 60.0 & 7.27M & \$11.57 / \$8.27 & 26.21 / 22.10 \\
\midrule
\textbf{10-System Macro Mean} & \textit{Across 320 runs} & 32.3 / 33.1 & 9.37M & \$3.90 / --- & \textbf{53.57 / 39.57} \\
\midrule
\multicolumn{6}{@{}l}{\textcolor{supplblue}{\textit{Validation Ablations on $\mathcal{G}_{\mathrm{val}}$ (8 Unseen Games, Frozen \texttt{Sol / Codex})}}} \\
\midrule
\texttt{gpt-5.6-sol} & Codex ($H_0$, $\phi_0$) & 8.9 / 9.2 & 0.75M & \$1.94 / \$1.42 & 53.48 / 30.13 \\
\texttt{gpt-5.6-sol} & Codex ($H_0\text{-Time}$) & 60.0 / 60.0 & 6.28M & \$4.21 / \$2.93 & 77.88 / 60.60 \\
\texttt{gpt-5.6-sol} & Codex ($H_{\mathrm{bal}}$, $\phi_2$) & 60.0 / 60.0 & 14.02M & \$7.71 / \$7.12 & 83.91 / 73.53 \\
\texttt{gpt-5.6-sol} & Codex ($H_{\mathrm{IL}}$, $\phi_4$) & 60.0 / 60.0 & 12.32M & \$6.50 / \$6.87 & 84.13 / 69.90 \\
\midrule
\multicolumn{6}{@{}l}{\textcolor{supplblue}{\textit{Zero-Shot Held-Out Deployment on $\mathcal{G}_{\mathrm{test}}$ (8 Unseen Games, Frozen \texttt{Sol / Codex})}}} \\
\midrule
\texttt{gpt-5.6-sol} & Codex ($H_0$, $\phi_0$) & 11.0 / 11.7 & 0.90M & \$2.37 / \$2.30 & 66.89 / 33.93 \\
\texttt{gpt-5.6-sol} & Codex ($H_{\mathrm{bal}}$, $\phi_2$) & 60.0 / 60.0 & 9.08M & \$5.58 / \$5.54 & 83.11 / 53.39 \\
\texttt{gpt-5.6-sol} & Codex ($H_{\mathrm{IL}}$, $\phi_4$) & 60.0 / 60.0 & 13.94M & \$11.79 / \$10.71 & 84.51 / 65.38 \\
\bottomrule
\end{tabular}
\end{table*}

\begin{figure*}[t]
\centering
\includegraphics[width=\textwidth]{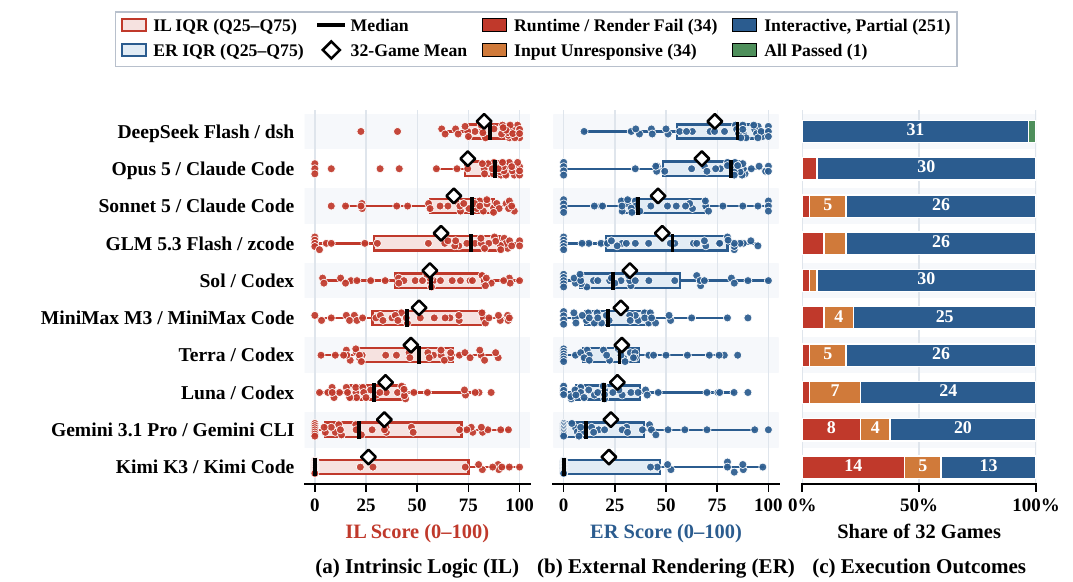}
\caption{\textbf{Score distributions and four-tier execution outcomes across all 320 reconstructions.} \textbf{(a, b)} Per-system boxplots (Q25, median, Q75), 32-game means (hollow diamonds), and game scores (circles) for IL (red) and ER (blue). \textbf{(c)} Mutually exclusive execution outcome shares across runtime/render failure ($10.6\%$), input unresponsiveness ($10.6\%$), interactive partial fidelity ($78.4\%$), and all criteria passed ($0.3\%$).}
\label{fig:s4-distributions}
\end{figure*}

\stepcounter{table}
\begin{table*}[t]
\centering
\renewcommand{\thetable}{S5a}\renewcommand{\theHtable}{S5a}\addtocounter{table}{-1}
\caption{\textbf{Per-game Intrinsic Logic (IL) scores ($0$--$100$) across all 32 games and 10 evaluated systems.} Columns follow 32-game mean IL rank: \textbf{DSH} = DeepSeek Flash / dsh, \textbf{Opus 5} = Opus 5 / Claude Code, \textbf{Sonnet 5} = Sonnet 5 / Claude Code, \textbf{GLM 5.3} = GLM 5.3 Flash / zcode, \textbf{Sol} = Sol / Codex, \textbf{MiniMax} = MiniMax M3 / MiniMax Code, \textbf{Terra} = Terra / Codex, \textbf{Luna} = Luna / Codex, \textbf{Gemini} = Gemini 3.1 Pro / Gemini CLI, \textbf{Kimi K3} = Kimi K3 / Kimi Code. Cell shading reflects five score bands ($<20, [20,40), [40,65), [65,85), \ge 85$); summary means and medians are computed prior to display rounding, and bottom-right entries macro-average the 10 systems.}
\label{tab:s6a-matrix}
\scriptsize
\setlength{\tabcolsep}{2.4pt}
\renewcommand{\arraystretch}{1.04}
\begin{tabular}{@{}llccccccccccr@{}}
\toprule
\textbf{Game} & \textbf{Env.} & \textbf{DSH} & \textbf{Opus 5} & \textbf{Sonnet 5} & \textbf{GLM 5.3} & \textbf{Sol} & \textbf{MiniMax} & \textbf{Terra} & \textbf{Luna} & \textbf{Gemini} & \textbf{Kimi K3} & \textbf{Mean} \\
\midrule
\multicolumn{13}{@{}l}{\textit{Train (16)}} \\
Kuro Neko Market & Web & \hcell{ilBandC}{40.4} & \hcell{ilBandE}{88.1} & \hcell{ilBandD}{71.2} & \hcell{ilBandC}{63.5} & \hcell{ilBandC}{49.0} & \hcell{ilBandC}{45.2} & \hcell{ilBandB}{34.6} & \hcell{ilBandC}{40.4} & \hcell{ilBandA}{0.0} & \hcell{ilBandA}{0.0} & 43.2 \\
Radius Raid & Web & \hcell{ilBandE}{95.0} & \hcell{ilBandE}{100.0} & \hcell{ilBandD}{75.3} & \hcell{ilBandE}{94.2} & \hcell{ilBandA}{17.7} & \hcell{ilBandD}{66.0} & \hcell{ilBandB}{23.1} & \hcell{ilBandA}{8.4} & \hcell{ilBandA}{5.1} & \hcell{ilBandA}{0.0} & 48.5 \\
Sokoban & Web & \hcell{ilBandE}{99.0} & \hcell{ilBandE}{97.4} & \hcell{ilBandE}{87.2} & \hcell{ilBandA}{0.0} & \hcell{ilBandC}{56.5} & \hcell{ilBandE}{94.2} & \hcell{ilBandE}{89.6} & \hcell{ilBandB}{20.1} & \hcell{ilBandD}{77.1} & \hcell{ilBandA}{0.0} & 62.1 \\
The Last Pawn & Web & \hcell{ilBandE}{94.5} & \hcell{ilBandE}{96.4} & \hcell{ilBandE}{93.5} & \hcell{ilBandE}{87.7} & \hcell{ilBandC}{58.0} & \hcell{ilBandD}{82.3} & \hcell{ilBandC}{58.0} & \hcell{ilBandC}{44.3} & \hcell{ilBandD}{76.4} & \hcell{ilBandE}{89.5} & 78.1 \\
Tindeath & Web & \hcell{ilBandE}{87.5} & \hcell{ilBandE}{87.5} & \hcell{ilBandD}{79.2} & \hcell{ilBandE}{100.0} & \hcell{ilBandC}{52.6} & \hcell{ilBandE}{94.4} & \hcell{ilBandD}{70.6} & \hcell{ilBandD}{73.6} & \hcell{ilBandD}{81.9} & \hcell{ilBandE}{100.0} & 82.7 \\
Tiny Yurts & Web & \hcell{ilBandD}{81.8} & \hcell{ilBandE}{87.2} & \hcell{ilBandE}{97.4} & \hcell{ilBandD}{78.2} & \hcell{ilBandA}{12.6} & \hcell{ilBandC}{42.3} & \hcell{ilBandA}{17.3} & \hcell{ilBandB}{20.4} & \hcell{ilBandB}{34.8} & \hcell{ilBandA}{0.0} & 47.2 \\
Dogfight & 3JS & \hcell{ilBandE}{94.4} & \hcell{ilBandD}{69.4} & \hcell{ilBandB}{23.0} & \hcell{ilBandB}{30.6} & \hcell{ilBandC}{56.3} & \hcell{ilBandB}{37.7} & \hcell{ilBandB}{20.2} & \hcell{ilBandA}{6.3} & \hcell{ilBandB}{34.9} & \hcell{ilBandB}{22.2} & 39.5 \\
Games FPS & 3JS & \hcell{ilBandD}{81.8} & \hcell{ilBandE}{90.9} & \hcell{ilBandD}{84.1} & \hcell{ilBandD}{74.2} & \hcell{ilBandB}{27.3} & \hcell{ilBandC}{51.5} & \hcell{ilBandA}{3.0} & \hcell{ilBandC}{42.4} & \hcell{ilBandD}{74.2} & \hcell{ilBandD}{81.8} & 61.1 \\
Mastermind & 3JS & \hcell{ilBandE}{100.0} & \hcell{ilBandE}{100.0} & \hcell{ilBandE}{95.0} & \hcell{ilBandE}{92.5} & \hcell{ilBandD}{71.1} & \hcell{ilBandE}{90.6} & \hcell{ilBandD}{66.4} & \hcell{ilBandE}{86.1} & \hcell{ilBandD}{70.7} & \hcell{ilBandE}{95.0} & 86.7 \\
Sky Isles & 3JS & \hcell{ilBandE}{96.2} & \hcell{ilBandE}{90.6} & \hcell{ilBandC}{61.2} & \hcell{ilBandC}{55.5} & \hcell{ilBandC}{54.7} & \hcell{ilBandC}{44.7} & \hcell{ilBandB}{21.9} & \hcell{ilBandA}{9.4} & \hcell{ilBandC}{47.2} & \hcell{ilBandA}{0.0} & 48.1 \\
Stack Tower & 3JS & \hcell{ilBandE}{100.0} & \hcell{ilBandE}{93.3} & \hcell{ilBandA}{15.0} & \hcell{ilBandE}{93.3} & \hcell{ilBandD}{81.7} & \hcell{ilBandD}{83.3} & \hcell{ilBandD}{73.3} & \hcell{ilBandB}{20.0} & \hcell{ilBandA}{10.0} & \hcell{ilBandD}{80.0} & 65.0 \\
Tower Defense & 3JS & \hcell{ilBandD}{78.2} & \hcell{ilBandE}{99.0} & \hcell{ilBandE}{88.8} & \hcell{ilBandE}{90.6} & \hcell{ilBandA}{3.8} & \hcell{ilBandD}{70.5} & \hcell{ilBandB}{39.9} & \hcell{ilBandA}{12.0} & \hcell{ilBandA}{0.0} & \hcell{ilBandA}{0.0} & 48.3 \\
Dodge the Creeps & Godot & \hcell{ilBandD}{74.7} & \hcell{ilBandD}{74.7} & \hcell{ilBandD}{80.5} & \hcell{ilBandE}{88.3} & \hcell{ilBandC}{40.9} & \hcell{ilBandB}{29.9} & \hcell{ilBandC}{55.2} & \hcell{ilBandB}{27.3} & \hcell{ilBandB}{22.7} & \hcell{ilBandA}{0.0} & 49.4 \\
PokeTetris & Godot & \hcell{ilBandD}{82.7} & \hcell{ilBandD}{82.7} & \hcell{ilBandD}{78.1} & \hcell{ilBandB}{24.4} & \hcell{ilBandD}{82.7} & \hcell{ilBandA}{19.3} & \hcell{ilBandC}{46.0} & \hcell{ilBandC}{43.7} & \hcell{ilBandB}{28.0} & \hcell{ilBandD}{73.5} & 56.1 \\
Qrawl & Godot & \hcell{ilBandE}{97.7} & \hcell{ilBandD}{84.6} & \hcell{ilBandD}{82.3} & \hcell{ilBandA}{0.0} & \hcell{ilBandE}{86.2} & \hcell{ilBandA}{15.4} & \hcell{ilBandA}{15.4} & \hcell{ilBandA}{15.4} & \hcell{ilBandE}{90.8} & \hcell{ilBandA}{0.0} & 48.8 \\
Roguelike & Godot & \hcell{ilBandD}{73.4} & \hcell{ilBandC}{41.2} & \hcell{ilBandD}{68.8} & \hcell{ilBandA}{0.0} & \hcell{ilBandD}{83.8} & \hcell{ilBandB}{39.3} & \hcell{ilBandC}{61.7} & \hcell{ilBandA}{17.0} & \hcell{ilBandA}{11.7} & \hcell{ilBandA}{0.0} & 39.7 \\
\midrule
\multicolumn{13}{@{}l}{\textit{Validation (8)}} \\
Norman the Necromancer & Web & \hcell{ilBandE}{91.2} & \hcell{ilBandE}{92.3} & \hcell{ilBandC}{40.0} & \hcell{ilBandE}{95.1} & \hcell{ilBandC}{57.0} & \hcell{ilBandA}{17.0} & \hcell{ilBandC}{61.6} & \hcell{ilBandA}{16.0} & \hcell{ilBandA}{13.0} & \hcell{ilBandE}{89.9} & 57.3 \\
Wall Go & Web & \hcell{ilBandE}{91.7} & \hcell{ilBandE}{92.0} & \hcell{ilBandD}{84.0} & \hcell{ilBandD}{84.9} & \hcell{ilBandB}{20.6} & \hcell{ilBandD}{81.6} & \hcell{ilBandC}{55.9} & \hcell{ilBandD}{80.2} & \hcell{ilBandC}{48.0} & \hcell{ilBandA}{0.0} & 63.9 \\
Wandering Wraith & Web & \hcell{ilBandB}{22.5} & \hcell{ilBandB}{31.9} & \hcell{ilBandB}{23.1} & \hcell{ilBandA}{5.6} & \hcell{ilBandA}{15.0} & \hcell{ilBandA}{0.0} & \hcell{ilBandA}{15.6} & \hcell{ilBandA}{8.5} & \hcell{ilBandA}{0.0} & \hcell{ilBandA}{0.0} & 12.2 \\
Claude of Duty & 3JS & \hcell{ilBandD}{68.8} & \hcell{ilBandC}{59.4} & \hcell{ilBandC}{45.3} & \hcell{ilBandD}{70.3} & \hcell{ilBandB}{34.4} & \hcell{ilBandD}{70.3} & \hcell{ilBandA}{14.1} & \hcell{ilBandB}{23.4} & \hcell{ilBandA}{0.0} & \hcell{ilBandA}{0.0} & 38.6 \\
Starter Kit Racing & 3JS & \hcell{ilBandD}{75.0} & \hcell{ilBandE}{95.0} & \hcell{ilBandE}{90.0} & \hcell{ilBandD}{65.0} & \hcell{ilBandE}{95.0} & \hcell{ilBandE}{95.0} & \hcell{ilBandE}{88.3} & \hcell{ilBandD}{78.3} & \hcell{ilBandB}{20.0} & \hcell{ilBandA}{0.0} & 70.2 \\
Unb1ok & 3JS & \hcell{ilBandE}{95.4} & \hcell{ilBandE}{96.2} & \hcell{ilBandE}{87.3} & \hcell{ilBandE}{90.8} & \hcell{ilBandE}{95.4} & \hcell{ilBandE}{85.0} & \hcell{ilBandD}{75.8} & \hcell{ilBandD}{73.1} & \hcell{ilBandE}{94.6} & \hcell{ilBandE}{86.9} & 88.0 \\
Bomberman & Godot & \hcell{ilBandD}{81.2} & \hcell{ilBandE}{89.6} & \hcell{ilBandD}{70.8} & \hcell{ilBandD}{81.2} & \hcell{ilBandC}{43.5} & \hcell{ilBandB}{20.6} & \hcell{ilBandD}{81.2} & \hcell{ilBandB}{34.9} & \hcell{ilBandA}{12.5} & \hcell{ilBandA}{0.0} & 51.6 \\
Match-3 & Godot & \hcell{ilBandE}{93.5} & \hcell{ilBandD}{82.9} & \hcell{ilBandB}{22.5} & \hcell{ilBandD}{82.9} & \hcell{ilBandD}{67.1} & \hcell{ilBandA}{3.3} & \hcell{ilBandD}{82.9} & \hcell{ilBandC}{48.4} & \hcell{ilBandB}{20.2} & \hcell{ilBandA}{0.0} & 50.4 \\
\midrule
\multicolumn{13}{@{}l}{\textit{Test (8)}} \\
Black Cat Squadron & Web & \hcell{ilBandD}{83.3} & \hcell{ilBandE}{91.7} & \hcell{ilBandC}{55.6} & \hcell{ilBandD}{68.3} & \hcell{ilBandA}{4.4} & \hcell{ilBandC}{40.6} & \hcell{ilBandA}{10.0} & \hcell{ilBandB}{23.9} & \hcell{ilBandA}{0.0} & \hcell{ilBandA}{0.0} & 37.8 \\
Dancing Onigiri & Web & \hcell{ilBandD}{82.1} & \hcell{ilBandA}{0.0} & \hcell{ilBandE}{94.6} & \hcell{ilBandE}{100.0} & \hcell{ilBandD}{75.8} & \hcell{ilBandE}{89.7} & \hcell{ilBandC}{63.3} & \hcell{ilBandC}{43.7} & \hcell{ilBandD}{84.5} & \hcell{ilBandA}{0.0} & 63.4 \\
Packabunchas & Web & \hcell{ilBandD}{70.0} & \hcell{ilBandA}{0.0} & \hcell{ilBandD}{65.0} & \hcell{ilBandA}{0.0} & \hcell{ilBandC}{41.0} & \hcell{ilBandB}{32.0} & \hcell{ilBandB}{20.0} & \hcell{ilBandC}{55.0} & \hcell{ilBandA}{0.0} & \hcell{ilBandA}{0.0} & 28.3 \\
Backrooms & 3JS & \hcell{ilBandC}{62.0} & \hcell{ilBandA}{0.0} & \hcell{ilBandC}{56.3} & \hcell{ilBandD}{68.8} & \hcell{ilBandD}{83.3} & \hcell{ilBandB}{23.3} & \hcell{ilBandB}{21.8} & \hcell{ilBandB}{30.2} & \hcell{ilBandA}{0.0} & \hcell{ilBandB}{28.4} & 37.4 \\
Catapult Siege & 3JS & \hcell{ilBandE}{96.7} & \hcell{ilBandE}{86.7} & \hcell{ilBandD}{80.6} & \hcell{ilBandD}{81.1} & \hcell{ilBandE}{92.2} & \hcell{ilBandC}{58.3} & \hcell{ilBandD}{80.6} & \hcell{ilBandC}{43.6} & \hcell{ilBandB}{34.0} & \hcell{ilBandA}{0.0} & 65.4 \\
CubeRun & 3JS & \hcell{ilBandE}{92.0} & \hcell{ilBandA}{8.0} & \hcell{ilBandA}{8.0} & \hcell{ilBandA}{8.0} & \hcell{ilBandD}{77.0} & \hcell{ilBandA}{8.0} & \hcell{ilBandC}{46.4} & \hcell{ilBandB}{25.0} & \hcell{ilBandA}{8.0} & \hcell{ilBandA}{0.0} & 28.1 \\
Snake & Godot & \hcell{ilBandE}{100.0} & \hcell{ilBandE}{100.0} & \hcell{ilBandE}{96.2} & \hcell{ilBandE}{96.2} & \hcell{ilBandE}{100.0} & \hcell{ilBandB}{33.3} & \hcell{ilBandD}{66.3} & \hcell{ilBandB}{31.7} & \hcell{ilBandD}{81.3} & \hcell{ilBandE}{91.3} & 79.6 \\
Veneno & Godot & \hcell{ilBandC}{63.6} & \hcell{ilBandD}{81.8} & \hcell{ilBandD}{72.7} & \hcell{ilBandA}{2.3} & \hcell{ilBandC}{61.4} & \hcell{ilBandC}{63.6} & \hcell{ilBandB}{22.7} & \hcell{ilBandA}{2.3} & \hcell{ilBandA}{4.5} & \hcell{ilBandA}{0.0} & 37.5 \\
\midrule
\textbf{32-Game Mean} & & \textbf{82.7} & \textbf{74.7} & \textbf{67.9} & \textbf{61.7} & \textbf{56.2} & \textbf{50.9} & \textbf{47.0} & \textbf{34.5} & \textbf{33.9} & \textbf{26.2} & \textbf{53.57} \\
\textbf{32-Game Median} & & 85.4 & 87.8 & 76.7 & 76.2 & 56.7 & 44.9 & 50.8 & 28.7 & 21.5 & 0.0 & 52.88 \\
\bottomrule
\end{tabular}
\end{table*}
\begin{table*}[t]
\centering
\renewcommand{\thetable}{S5b}\renewcommand{\theHtable}{S5b}\addtocounter{table}{-1}
\caption{\textbf{Per-game External Rendering (ER) scores ($0$--$100$) across all 32 games and 10 evaluated systems.} Columns follow 32-game mean IL rank: \textbf{DSH} = DeepSeek Flash / dsh, \textbf{Opus 5} = Opus 5 / Claude Code, \textbf{Sonnet 5} = Sonnet 5 / Claude Code, \textbf{GLM 5.3} = GLM 5.3 Flash / zcode, \textbf{Sol} = Sol / Codex, \textbf{MiniMax} = MiniMax M3 / MiniMax Code, \textbf{Terra} = Terra / Codex, \textbf{Luna} = Luna / Codex, \textbf{Gemini} = Gemini 3.1 Pro / Gemini CLI, \textbf{Kimi K3} = Kimi K3 / Kimi Code. Cell shading reflects five score bands ($<20, [20,40), [40,65), [65,85), \ge 85$); summary means and medians are computed prior to display rounding, and bottom-right entries macro-average the 10 systems.}
\label{tab:s6b-matrix}
\scriptsize
\setlength{\tabcolsep}{2.4pt}
\renewcommand{\arraystretch}{1.04}
\begin{tabular}{@{}llccccccccccr@{}}
\toprule
\textbf{Game} & \textbf{Env.} & \textbf{DSH} & \textbf{Opus 5} & \textbf{Sonnet 5} & \textbf{GLM 5.3} & \textbf{Sol} & \textbf{MiniMax} & \textbf{Terra} & \textbf{Luna} & \textbf{Gemini} & \textbf{Kimi K3} & \textbf{Mean} \\
\midrule
\multicolumn{13}{@{}l}{\textit{Train (16)}} \\
Kuro Neko Market & Web & \hcell{erBandD}{83.9} & \hcell{erBandE}{88.6} & \hcell{erBandC}{50.7} & \hcell{erBandC}{63.4} & \hcell{erBandC}{41.6} & \hcell{erBandC}{41.6} & \hcell{erBandC}{41.6} & \hcell{erBandB}{32.9} & \hcell{erBandA}{0.0} & \hcell{erBandA}{0.0} & 44.4 \\
Radius Raid & Web & \hcell{erBandE}{97.2} & \hcell{erBandE}{91.7} & \hcell{erBandD}{77.8} & \hcell{erBandD}{69.4} & \hcell{erBandA}{0.0} & \hcell{erBandB}{22.2} & \hcell{erBandA}{19.4} & \hcell{erBandA}{3.7} & \hcell{erBandA}{0.0} & \hcell{erBandA}{0.0} & 38.1 \\
Sokoban & Web & \hcell{erBandD}{84.5} & \hcell{erBandD}{76.5} & \hcell{erBandC}{62.9} & \hcell{erBandA}{0.0} & \hcell{erBandA}{11.3} & \hcell{erBandB}{36.5} & \hcell{erBandB}{32.5} & \hcell{erBandA}{3.5} & \hcell{erBandB}{30.8} & \hcell{erBandA}{0.0} & 33.9 \\
The Last Pawn & Web & \hcell{erBandE}{95.0} & \hcell{erBandD}{80.0} & \hcell{erBandC}{55.0} & \hcell{erBandD}{65.0} & \hcell{erBandD}{65.0} & \hcell{erBandB}{35.0} & \hcell{erBandC}{50.0} & \hcell{erBandC}{40.0} & \hcell{erBandD}{70.0} & \hcell{erBandD}{80.0} & 63.5 \\
Tindeath & Web & \hcell{erBandE}{87.8} & \hcell{erBandE}{87.8} & \hcell{erBandD}{69.4} & \hcell{erBandE}{87.8} & \hcell{erBandA}{0.0} & \hcell{erBandC}{52.2} & \hcell{erBandB}{29.4} & \hcell{erBandC}{40.8} & \hcell{erBandC}{59.2} & \hcell{erBandE}{87.8} & 60.2 \\
Tiny Yurts & Web & \hcell{erBandC}{42.9} & \hcell{erBandE}{85.7} & \hcell{erBandB}{28.6} & \hcell{erBandB}{28.6} & \hcell{erBandA}{0.0} & \hcell{erBandA}{0.0} & \hcell{erBandA}{0.0} & \hcell{erBandA}{0.0} & \hcell{erBandB}{28.6} & \hcell{erBandA}{0.0} & 21.4 \\
Dogfight & 3JS & \hcell{erBandC}{62.9} & \hcell{erBandC}{45.7} & \hcell{erBandA}{0.0} & \hcell{erBandC}{54.3} & \hcell{erBandA}{8.6} & \hcell{erBandA}{0.0} & \hcell{erBandA}{0.0} & \hcell{erBandB}{28.6} & \hcell{erBandA}{17.1} & \hcell{erBandC}{45.7} & 26.3 \\
Games FPS & 3JS & \hcell{erBandE}{93.3} & \hcell{erBandE}{100.0} & \hcell{erBandE}{100.0} & \hcell{erBandD}{83.3} & \hcell{erBandA}{14.6} & \hcell{erBandB}{20.8} & \hcell{erBandA}{11.5} & \hcell{erBandA}{8.3} & \hcell{erBandE}{93.3} & \hcell{erBandD}{83.3} & 60.9 \\
Mastermind & 3JS & \hcell{erBandE}{87.5} & \hcell{erBandE}{87.5} & \hcell{erBandE}{87.5} & \hcell{erBandD}{68.8} & \hcell{erBandC}{54.3} & \hcell{erBandC}{51.5} & \hcell{erBandC}{60.4} & \hcell{erBandD}{75.4} & \hcell{erBandA}{13.6} & \hcell{erBandE}{87.5} & 67.4 \\
Sky Isles & 3JS & \hcell{erBandB}{37.0} & \hcell{erBandD}{68.8} & \hcell{erBandA}{0.0} & \hcell{erBandA}{18.3} & \hcell{erBandA}{5.8} & \hcell{erBandA}{5.8} & \hcell{erBandA}{5.8} & \hcell{erBandA}{0.0} & \hcell{erBandA}{5.8} & \hcell{erBandA}{0.0} & 14.7 \\
Stack Tower & 3JS & \hcell{erBandD}{78.6} & \hcell{erBandE}{87.1} & \hcell{erBandA}{0.0} & \hcell{erBandE}{91.4} & \hcell{erBandB}{32.9} & \hcell{erBandB}{39.5} & \hcell{erBandB}{26.7} & \hcell{erBandB}{20.0} & \hcell{erBandA}{6.7} & \hcell{erBandC}{52.4} & 43.5 \\
Tower Defense & 3JS & \hcell{erBandC}{43.3} & \hcell{erBandC}{49.4} & \hcell{erBandA}{18.4} & \hcell{erBandB}{30.6} & \hcell{erBandA}{8.2} & \hcell{erBandC}{44.9} & \hcell{erBandB}{22.4} & \hcell{erBandA}{12.2} & \hcell{erBandA}{0.0} & \hcell{erBandA}{0.0} & 22.9 \\
Dodge the Creeps & Godot & \hcell{erBandD}{71.5} & \hcell{erBandE}{86.2} & \hcell{erBandD}{70.8} & \hcell{erBandE}{86.2} & \hcell{erBandD}{66.9} & \hcell{erBandC}{42.3} & \hcell{erBandD}{78.5} & \hcell{erBandD}{70.0} & \hcell{erBandB}{38.5} & \hcell{erBandA}{0.0} & 61.1 \\
PokeTetris & Godot & \hcell{erBandE}{89.1} & \hcell{erBandE}{98.6} & \hcell{erBandB}{28.2} & \hcell{erBandB}{21.4} & \hcell{erBandB}{32.3} & \hcell{erBandB}{32.3} & \hcell{erBandD}{75.9} & \hcell{erBandB}{36.4} & \hcell{erBandA}{0.0} & \hcell{erBandE}{97.3} & 51.1 \\
Qrawl & Godot & \hcell{erBandE}{94.2} & \hcell{erBandD}{83.1} & \hcell{erBandD}{69.2} & \hcell{erBandA}{12.3} & \hcell{erBandD}{81.9} & \hcell{erBandA}{18.5} & \hcell{erBandA}{0.0} & \hcell{erBandA}{0.0} & \hcell{erBandC}{41.9} & \hcell{erBandA}{0.0} & 40.1 \\
Roguelike & Godot & \hcell{erBandE}{100.0} & \hcell{erBandD}{80.0} & \hcell{erBandE}{100.0} & \hcell{erBandA}{0.0} & \hcell{erBandE}{100.0} & \hcell{erBandD}{80.0} & \hcell{erBandB}{30.0} & \hcell{erBandB}{27.0} & \hcell{erBandA}{0.0} & \hcell{erBandA}{0.0} & 51.7 \\
\midrule
\multicolumn{13}{@{}l}{\textit{Validation (8)}} \\
Norman the Necromancer & Web & \hcell{erBandD}{73.7} & \hcell{erBandD}{74.2} & \hcell{erBandB}{31.3} & \hcell{erBandD}{83.3} & \hcell{erBandA}{16.7} & \hcell{erBandA}{11.1} & \hcell{erBandB}{34.8} & \hcell{erBandA}{5.6} & \hcell{erBandA}{14.6} & \hcell{erBandC}{42.4} & 38.8 \\
Wall Go & Web & \hcell{erBandE}{96.4} & \hcell{erBandC}{62.5} & \hcell{erBandB}{37.2} & \hcell{erBandC}{52.1} & \hcell{erBandB}{22.5} & \hcell{erBandC}{62.5} & \hcell{erBandB}{27.8} & \hcell{erBandD}{83.2} & \hcell{erBandA}{0.0} & \hcell{erBandA}{0.0} & 44.4 \\
Wandering Wraith & Web & \hcell{erBandB}{33.0} & \hcell{erBandB}{35.0} & \hcell{erBandB}{35.0} & \hcell{erBandA}{0.0} & \hcell{erBandA}{0.0} & \hcell{erBandA}{12.0} & \hcell{erBandA}{0.0} & \hcell{erBandB}{20.0} & \hcell{erBandA}{0.0} & \hcell{erBandA}{0.0} & 13.5 \\
Claude of Duty & 3JS & \hcell{erBandB}{35.2} & \hcell{erBandC}{45.5} & \hcell{erBandB}{35.2} & \hcell{erBandB}{26.1} & \hcell{erBandA}{5.1} & \hcell{erBandA}{15.0} & \hcell{erBandA}{12.5} & \hcell{erBandA}{0.0} & \hcell{erBandA}{8.5} & \hcell{erBandA}{0.0} & 18.3 \\
Starter Kit Racing & 3JS & \hcell{erBandE}{85.4} & \hcell{erBandD}{83.3} & \hcell{erBandB}{31.2} & \hcell{erBandD}{83.3} & \hcell{erBandA}{8.3} & \hcell{erBandB}{39.6} & \hcell{erBandA}{8.3} & \hcell{erBandA}{8.3} & \hcell{erBandA}{8.3} & \hcell{erBandA}{0.0} & 35.6 \\
Unb1ok & 3JS & \hcell{erBandE}{100.0} & \hcell{erBandE}{100.0} & \hcell{erBandE}{100.0} & \hcell{erBandD}{80.0} & \hcell{erBandE}{90.0} & \hcell{erBandE}{90.0} & \hcell{erBandE}{85.0} & \hcell{erBandE}{90.0} & \hcell{erBandE}{100.0} & \hcell{erBandD}{80.0} & 91.5 \\
Bomberman & Godot & \hcell{erBandE}{86.5} & \hcell{erBandD}{83.7} & \hcell{erBandC}{61.5} & \hcell{erBandD}{76.0} & \hcell{erBandB}{31.7} & \hcell{erBandA}{16.3} & \hcell{erBandD}{71.2} & \hcell{erBandB}{24.0} & \hcell{erBandC}{51.0} & \hcell{erBandA}{0.0} & 50.2 \\
Match-3 & Godot & \hcell{erBandE}{92.9} & \hcell{erBandD}{83.3} & \hcell{erBandC}{59.5} & \hcell{erBandD}{76.2} & \hcell{erBandD}{66.7} & \hcell{erBandA}{0.0} & \hcell{erBandB}{35.0} & \hcell{erBandD}{76.2} & \hcell{erBandC}{42.9} & \hcell{erBandA}{0.0} & 53.3 \\
\midrule
\multicolumn{13}{@{}l}{\textit{Test (8)}} \\
Black Cat Squadron & Web & \hcell{erBandE}{87.5} & \hcell{erBandE}{85.0} & \hcell{erBandB}{28.5} & \hcell{erBandC}{41.5} & \hcell{erBandA}{8.0} & \hcell{erBandA}{12.5} & \hcell{erBandB}{21.0} & \hcell{erBandA}{15.0} & \hcell{erBandA}{7.5} & \hcell{erBandA}{0.0} & 30.6 \\
Dancing Onigiri & Web & \hcell{erBandE}{94.9} & \hcell{erBandA}{0.0} & \hcell{erBandE}{94.9} & \hcell{erBandE}{94.9} & \hcell{erBandD}{68.8} & \hcell{erBandC}{42.9} & \hcell{erBandC}{43.9} & \hcell{erBandA}{19.3} & \hcell{erBandC}{45.0} & \hcell{erBandA}{0.0} & 50.5 \\
Packabunchas & Web & \hcell{erBandC}{51.0} & \hcell{erBandA}{0.0} & \hcell{erBandB}{33.0} & \hcell{erBandA}{0.0} & \hcell{erBandA}{0.0} & \hcell{erBandA}{6.0} & \hcell{erBandA}{0.0} & \hcell{erBandA}{6.0} & \hcell{erBandA}{0.0} & \hcell{erBandA}{0.0} & 9.6 \\
Backrooms & 3JS & \hcell{erBandC}{56.7} & \hcell{erBandA}{0.0} & \hcell{erBandB}{33.3} & \hcell{erBandB}{23.3} & \hcell{erBandB}{23.3} & \hcell{erBandA}{16.7} & \hcell{erBandA}{0.0} & \hcell{erBandA}{16.7} & \hcell{erBandA}{0.0} & \hcell{erBandA}{0.0} & 17.0 \\
Catapult Siege & 3JS & \hcell{erBandC}{50.0} & \hcell{erBandC}{45.0} & \hcell{erBandA}{19.0} & \hcell{erBandA}{9.0} & \hcell{erBandB}{28.0} & \hcell{erBandA}{5.0} & \hcell{erBandB}{28.0} & \hcell{erBandA}{0.0} & \hcell{erBandA}{4.0} & \hcell{erBandA}{0.0} & 18.8 \\
CubeRun & 3JS & \hcell{erBandA}{10.0} & \hcell{erBandA}{0.0} & \hcell{erBandA}{0.0} & \hcell{erBandA}{0.0} & \hcell{erBandB}{25.0} & \hcell{erBandA}{0.0} & \hcell{erBandA}{10.0} & \hcell{erBandA}{10.0} & \hcell{erBandA}{0.0} & \hcell{erBandA}{0.0} & 5.5 \\
Snake & Godot & \hcell{erBandE}{100.0} & \hcell{erBandE}{95.5} & \hcell{erBandC}{42.6} & \hcell{erBandD}{80.3} & \hcell{erBandD}{83.3} & \hcell{erBandA}{9.1} & \hcell{erBandB}{34.1} & \hcell{erBandC}{46.2} & \hcell{erBandB}{31.2} & \hcell{erBandC}{50.8} & 57.3 \\
Veneno & Godot & \hcell{erBandC}{60.0} & \hcell{erBandD}{70.0} & \hcell{erBandA}{15.0} & \hcell{erBandB}{35.0} & \hcell{erBandB}{35.0} & \hcell{erBandB}{32.5} & \hcell{erBandA}{12.5} & \hcell{erBandB}{20.0} & \hcell{erBandB}{20.0} & \hcell{erBandA}{0.0} & 30.0 \\
\midrule
\textbf{32-Game Mean} & & \textbf{73.8} & \textbf{67.5} & \textbf{46.1} & \textbf{48.2} & \textbf{32.4} & \textbf{27.9} & \textbf{28.4} & \textbf{26.2} & \textbf{23.1} & \textbf{22.1} & \textbf{39.57} \\
\textbf{32-Game Median} & & 84.9 & 81.5 & 36.2 & 53.2 & 24.2 & 21.5 & 27.2 & 19.7 & 11.1 & 0.0 & 35.96 \\
\bottomrule
\end{tabular}
\end{table*}
\renewcommand{\thetable}{S\arabic{table}}\renewcommand{\theHtable}{S\arabic{table}}

Across the 798 IL and 350 ER criteria, evaluation combines three complementary evidence families (Prompt Box~F.2). Comparing candidate frames against reference screenshots via raw pixel differences, SSIM, or global histograms produces high false-negative rates whenever an agent synthesizes valid custom artwork, slightly different font metrics, or continuous background motion (\eg, starfields where two distinct states differ by $<1\%$ mean intensity). Accordingly, programmatic checks ($435$ criteria, $37.9\%$: $429$ IL, $6$ ER) are reserved for candidate self-comparison invariants (\eg, verifying that a non-blank screen freezes while paused and updates upon movement), viewport/process health, and exact score or state updates. Cross-implementation visual and behavioral comparisons against reference states ($630$ criteria, $54.9\%$: $296$ IL, $334$ ER) are evaluated by \texttt{Gemini 3.1 Pro Preview} at temperature $0$ (greedy decoding) against explicit semantic checklists while tolerating benign visual variations such as particle effects or animation phase. The remaining $83$ criteria ($7.2\%$: $73$ IL, $10$ ER across 18 games) invoke an isolated read-only \texttt{Claude Opus 5.5} source-code judge over runtime-loaded code only (\eg, 7-bag piece sampling, weighted drop tables, or cooldown formulas), where every verdict is post-validated programmatically against disk line ranges and verbatim substrings. Finally, if a candidate replica fails to launch, stalls on a menu screen, or fails an interactive gameplay prerequisite required to reach a target mid-game state, the unreached downstream criteria receive $y_r = 0$.

\section{Benchmark Results and Functional Bottlenecks}
\label{sec:app-c}

\subsection{Evaluated Systems and Complete Per-Game Score Matrices}
\label{sec:app-c1}

\begin{figure*}[t]
\centering
\includegraphics[width=\textwidth]{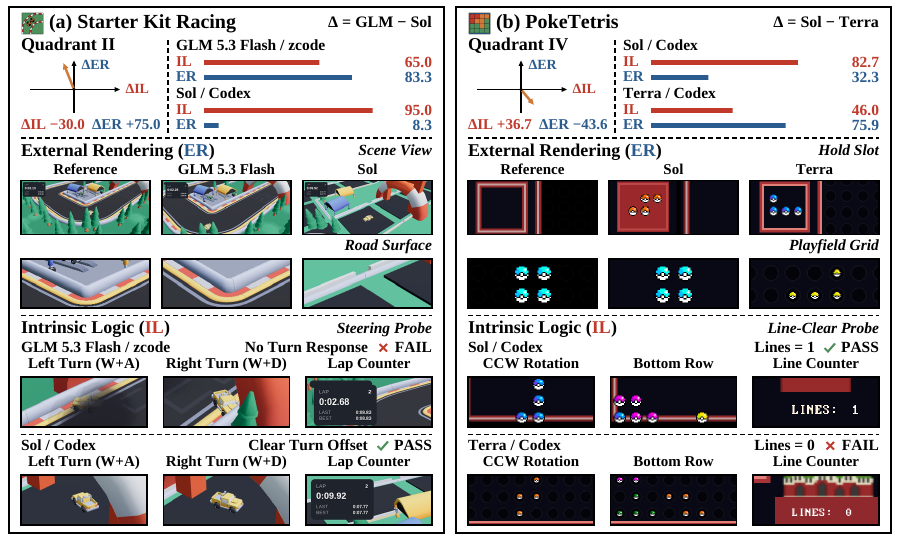}
\caption{\textbf{Within-game bidirectional IL--ER rank reversals (same game, different models).} Pairwise differences report $\Delta\mathrm{IL} = \mathrm{IL}(A) - \mathrm{IL}(B)$ (red) and $\Delta\mathrm{ER} = \mathrm{ER}(A) - \mathrm{ER}(B)$ (blue) for $\Delta = A - B$: \textbf{(a)} Quadrant~II ($\Delta\mathrm{IL} = -30.0, \Delta\mathrm{ER} = +75.0$) between \texttt{GLM 5.3 Flash / zcode} and \texttt{Sol / Codex} on \emph{Starter Kit Racing}; \textbf{(b)} Quadrant~IV ($\Delta\mathrm{IL} = +36.7, \Delta\mathrm{ER} = -43.6$) between \texttt{Sol / Codex} and \texttt{Terra / Codex} on \emph{PokeTetris}.}
\label{fig:s5-reversals}
\end{figure*}

\begin{figure}[!tb]
\centering
\includegraphics[width=\columnwidth]{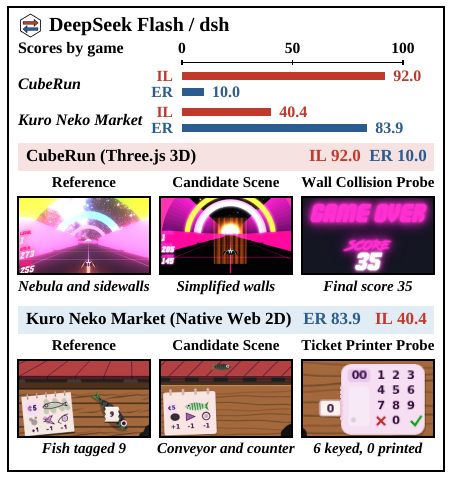}
\caption{\textbf{Within-model cross-game IL--ER polarity reversal (\texttt{DeepSeek Flash / dsh}).} With model and harness held fixed, the same agent shifts from a logic-dominant reconstruction on 3D \emph{CubeRun} ($92.0$ IL vs.\ $10.0$ ER, red banner) to a rendering-dominant reconstruction on 2D \emph{Kuro Neko Market} ($83.9$ ER vs.\ $40.4$ IL, blue banner).}
\label{fig:s6-cross-game-reversals}
\end{figure}

Because interactive world reconstruction requires an agent to interleave black-box probing, multi-file code synthesis, and local runtime debugging over a 60-minute horizon, capabilities depend jointly on the foundation model and its surrounding agentic harness. Table~\ref{tab:s4-systems-cost} (top) documents model identifiers, harness pairings, active runtime, token volume, and API cost across all 10 evaluated systems ($320$ total runs), referred to below by short \texttt{Model / Harness} names (\eg, \texttt{Sol / Codex} for \texttt{gpt-5.6-sol}). Despite receiving the identical 60-minute allowance and explicit instructions to iterate throughout the window, autonomous persistence varies widely: \texttt{Opus 5 / Claude Code} and \texttt{GLM 5.3 Flash / zcode} sustain median active sessions of $60.0\,\text{min}$ and \texttt{DeepSeek Flash / dsh} averages $41.6\,\text{min}$, whereas \texttt{Sol / Codex} terminates voluntarily after a mean of only $9.7\,\text{min}$ (median $9.1\,\text{min}$) once an initial prototype compiles---directly motivating both the phase-budgeting discipline of \methodname{} and our time-matched $H_0\text{-Time}$ control in Sec.~\ref{sec:ablations}.

Computing API costs under unified official public list prices (Tab.~\ref{tab:s4-systems-cost}, top; Fig.~\ref{fig:s13-cost-pareto}a), 320-run macro-means reach $\$3.90$ and $9.37\text{M}$ tokens per game. Per-game expenditure spans over $200\times$, from $\$0.08$ on \texttt{Luna / Codex} to $\$15.75$ on \texttt{Opus 5 / Claude Code}, decoupling sharply from raw token volume due to API pricing structure and exploration depth. Notably, \texttt{DeepSeek Flash / dsh} processes the largest context per game ($34.02\text{M}$ tokens) yet, under low public per-token pricing, leads the cost--performance Pareto frontier at just $\$0.62$/game ($25.4\times$ cheaper than \texttt{Opus 5} while leading by $+8.00$ IL and $+6.33$ ER; Fig.~\ref{fig:s13-cost-pareto}a). Together with \texttt{Luna / Codex} ($\$0.08$/game), \texttt{Terra / Codex} ($\$0.48$/game), and \texttt{GLM 5.3 Flash / zcode} ($\$0.53$/game), only four systems lie on this Pareto frontier, whereas early-stopping \texttt{Codex} baselines (\texttt{Sol}, \texttt{Terra}, \texttt{Luna}; $<0.9\text{M}$ tokens) under-spend their 60-minute window and \texttt{Kimi K3 / Kimi Code} ($\$11.57$/game, $58.9\,\text{min}$) expends high cost in unproductive debugging loops.

Tables~\ref{tab:s6a-matrix} and \ref{tab:s6b-matrix} report the complete $32 \times 10$ per-game Intrinsic Logic (IL, red shading) and External Rendering (ER, blue shading) matrices. Task difficulty spans a wide dynamic range: structured discrete games such as \emph{Mastermind} ($86.7$ IL / $67.4$ ER), \emph{Tindeath} ($82.7$ IL / $60.2$ ER), and \emph{Snake} ($79.6$ IL / $57.3$ ER) achieve high 10-system averages, whereas tightly coupled continuous 3D or multi-stage worlds such as \emph{Wandering Wraith} ($12.2$ IL / $13.5$ ER), \emph{CubeRun} ($28.1$ IL / $5.5$ ER), and \emph{Claude of Duty} ($38.6$ IL / $18.3$ ER) remain challenging even for frontier systems.

\subsection{Score Dispersion and Four-Tier Execution Funnel}
\label{sec:app-c2}

\begin{figure}[!tb]
\centering
\includegraphics[width=\columnwidth]{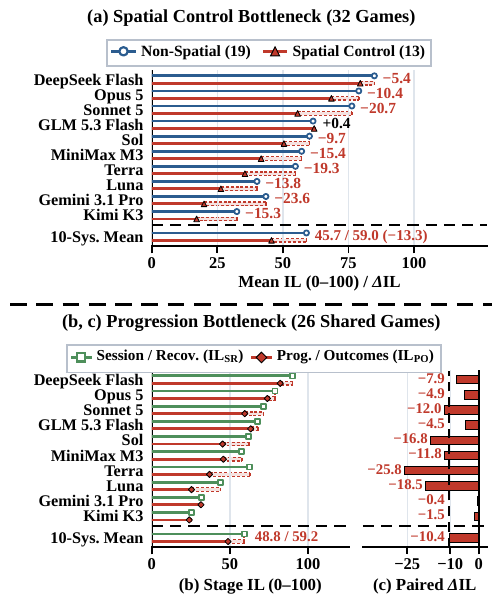}
\caption{\textbf{Cross-system functional bottlenecks across \benchname{}.} Dashed pale-red segments on each lower track mark the score lost relative to the upper track, and the bottom row below the dashed line reports the 10-system mean. \textbf{(a)} Mean IL on 19 non-spatial games (hollow blue circles) vs.\ 13 \emph{Spatial Control} games (red triangles; $\Delta\mathrm{IL} < 0$ on $9/10$ systems). \textbf{(b, c)} Paired stage comparison on the \emph{exact same 26 games} containing both $\mathrm{IL}_{\mathrm{SR}}$ (hollow green squares) and $\mathrm{IL}_{\mathrm{PO}}$ (red diamonds), with extracted drops $\Delta\mathrm{IL} = \mathrm{IL}_{\mathrm{PO}} - \mathrm{IL}_{\mathrm{SR}}$ ($<0$ on all $10/10$ systems; mean $-10.4$).}
\label{fig:s7-bottlenecks}
\end{figure}

\begin{figure}[!tb]
\centering
\includegraphics[width=\columnwidth]{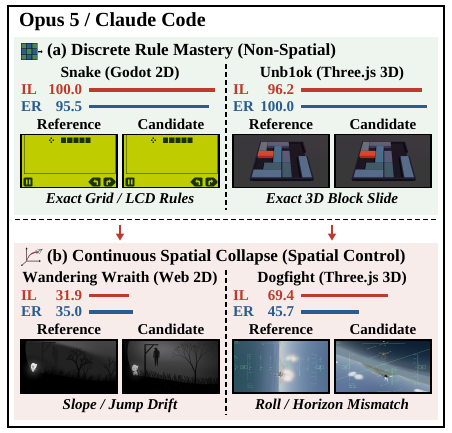}
\caption{\textbf{Discrete rule mastery versus continuous spatial-control collapse within \texttt{Opus 5 / Claude Code}.} \textbf{(a)} High-fidelity discrete rule reconstruction across 2D \emph{Snake} and 3D \emph{Unb1ok}. \textbf{(b)} Sharp spatial-control degradation on continuous 2D \emph{Wandering Wraith} and 3D \emph{Dogfight}.}
\label{fig:s8-spatial-cases}
\end{figure}

Figure~\ref{fig:s4-distributions} (together with Tabs.~\ref{tab:s6a-matrix}--\ref{tab:s6b-matrix}) reveals substantial within-system dispersion and heavy left-tail failures masked by mean scores alone. Lower-ranked systems exhibit pronounced bimodality: \texttt{Kimi K3 / Kimi Code} and \texttt{Gemini 3.1 Pro / Gemini CLI} exceed $80$ IL on several discrete 2D games yet record medians of $0.0$ and $21.5$ IL due to frequent runtime or input-binding failures. Even among top systems, 3D scene reconstruction triggers a steep rendering drop: \texttt{DeepSeek Flash / dsh} scores $81.1$ ER on 2D games (Native Web + Godot) versus $61.7$ ER on 3D Three.js games ($\Delta\mathrm{ER} = -19.4$), and \texttt{Opus 5 / Claude Code} drops from $72.4$ ER (2D) to $59.4$ ER (3D, $\Delta\mathrm{ER} = -13.0$; \texttt{Sonnet 5} drops from $52.6$ to $35.4$, $\Delta\mathrm{ER} = -17.2$), confirming that 3D camera framing, lighting, and procedural geometry pose distinct perceptual challenges beyond code generation.

Decomposing all 320 candidate runs into four mutually exclusive execution tiers (Fig.~\ref{fig:s4-distributions}c) clarifies where reconstructions fail:
\begin{enumerate}[leftmargin=1.5em,itemsep=1.5pt,topsep=2.5pt]
  \item \textbf{Runtime or Render Failure ($34/320$, $10.6\%$):} Agent-generated replicas that fail to launch due to defective candidate code or asset wiring, or that render only a blank, crashed, or non-viable viewport.
  \item \textbf{Input Unresponsive ($34/320$, $10.6\%$):} Replicas that render an initial title or board view cleanly but fail the human-input responsiveness gate (\eg, broken pointer-lock listeners, mismatched event bindings, or start overlays that never enter active play).
  \item \textbf{Interactive, Partial Fidelity ($251/320$, $78.4\%$):} Over three-quarters of all replicas run offline and respond to live player inputs, yet lose substantial credit on coupled mid-game mechanics, state resets, or visual fidelity.
  \item \textbf{All Criteria Passed ($1/320$, $0.3\%$):} Only a single run across the entire benchmark---\texttt{DeepSeek Flash / dsh} on \emph{Snake} ($100.0$ IL / $100.0$ ER)---satisfies every behavioral and visual criterion, underscoring that \benchname{} remains far from saturation.
\end{enumerate}

\subsection{Cross-Model and Cross-Game IL--ER Polarity Reversals}
\label{sec:app-c3}

Ordering each system pair $(A, B)$ by overall benchmark rank (Tab.~\ref{tab:benchmark-main} of the main paper) across all $\binom{10}{2} \times 32 = 1{,}440$ within-game comparisons yields $1{,}258$ tie-free pairs on both axes (Fig.~\ref{fig:il-er-quadrants} of the main paper): $869$ ($69.08\%$) in Quadrant~I ($\Delta\mathrm{IL} > 0, \Delta\mathrm{ER} > 0$), $197$ ($15.66\%$) in Quadrant~III ($\Delta\mathrm{IL} < 0, \Delta\mathrm{ER} < 0$), $90$ ($7.15\%$) in Quadrant~II ($\Delta\mathrm{IL} < 0, \Delta\mathrm{ER} > 0$), and $102$ ($8.11\%$) in Quadrant~IV ($\Delta\mathrm{IL} > 0, \Delta\mathrm{ER} < 0$), totaling $192 / 1{,}258 = 15.26\%$ strict rank reversals. Figure~\ref{fig:s5-reversals} demonstrates both cross-model reversal directions under identical evaluation trajectories: on \emph{Starter Kit Racing} (Fig.~\ref{fig:s5-reversals}a), \texttt{GLM 5.3 Flash / zcode} reconstructs curved asphalt, curbs, pit canopies, and pine forest ($83.3$ ER) yet fails left/right steering response ($65.0$ IL), whereas \texttt{Sol / Codex} recovers responsive driving physics and lap timing ($95.0$ IL) using bare grey geometry ($8.3$ ER; $\Delta\mathrm{IL} = -30.0, \Delta\mathrm{ER} = +75.0$). Conversely on \emph{PokeTetris} (Fig.~\ref{fig:s5-reversals}b), \texttt{Sol / Codex} implements valid rotation and row clearing (\texttt{Lines = 1}, $82.7$ IL) on an unstyled grid ($32.3$ ER), whereas \texttt{Terra / Codex} renders faithful Pokeball boards ($75.9$ ER) that fail counter-clockwise rotation and never clear completed rows (\texttt{Lines = 0}, $46.0$ IL; $\Delta\mathrm{IL} = +36.7, \Delta\mathrm{ER} = -43.6$).

Crucially, this decoupling is not merely a static trait of ``logic-heavy'' versus ``visual-heavy'' models: even with model and harness held fixed, the \emph{same} agent can invert its dominant capability across task structures (Fig.~\ref{fig:s6-cross-game-reversals}). For instance, \texttt{DeepSeek Flash / dsh}---the top-ranked system overall---prioritizes exact kinematic corridor bounds over procedural shader aesthetics on 3D \emph{CubeRun} ($92.0$ IL vs.\ $10.0$ ER), yet faithfully reproduces 2D shop artwork while miswiring multi-step ticket-printer and drag-and-tag interactions on \emph{Kuro Neko Market} ($40.4$ IL vs.\ $83.9$ ER). Evaluating IL and ER as orthogonal axes is therefore essential both across systems and across games.

\subsection{Functional Bottlenecks and Spatial-Control Collapse}
\label{sec:app-c4}

Figures~\ref{fig:s7-bottlenecks}--\ref{fig:s8-spatial-cases} substantiate the two diagnostic bottlenecks highlighted in Sec.~\ref{sec:functional-diagnosis}. First, comparing the 13 games requiring continuous \emph{Spatial Control} against the 19 discrete/non-spatial games reveals a macro-average drop of $\Delta\mathrm{IL} = -13.3$ points across systems ($45.7$ vs.\ $59.0$ IL, alongside $29.2$ vs.\ $46.7$ ER; reaching $-23.6$ IL on \texttt{Gemini 3.1 Pro}, $-20.7$ on \texttt{Sonnet 5}, and $-19.3$ on \texttt{Terra}; Fig.~\ref{fig:s7-bottlenecks}a). Crucially, Fig.~\ref{fig:s8-spatial-cases} demonstrates that this drop is \emph{not} confounded by 3D rendering complexity alone: \texttt{Opus 5 / Claude Code} masters discrete 2D \emph{Snake} ($100.0$ IL / $95.5$ ER) and 3D \emph{Unb1ok} ($96.2$ IL / $100.0$ ER) yet drops sharply on continuous 2D \emph{Wandering Wraith} ($31.9$ IL / $35.0$ ER) and 3D \emph{Dogfight} ($69.4$ IL / $45.7$ ER).

Second, whereas Tab.~\ref{tab:benchmark-main} of the main paper reports unpaired category means across all applicable games ($47.50$ across 28 PO games vs.\ $60.03$ across 30 SR games), Fig.~\ref{fig:s7-bottlenecks}b--c eliminates cross-game difficulty confounding by restricting evaluation strictly to the 26 games containing both \emph{Session \& Recovery} and \emph{Progression \& Outcomes}. Across these identical 26 games, 10-system macro IL drops from $59.18$ ($\mathrm{IL}_{\mathrm{SR}}$) to $48.78$ ($\mathrm{IL}_{\mathrm{PO}}$), yielding the paired deficit of $\Delta\mathrm{IL} = -10.40$ reported in Sec.~\ref{sec:functional-diagnosis} that is negative for \emph{all 10 evaluated systems} (from $-0.4$ on \texttt{Gemini 3.1 Pro} to $-25.8$ on \texttt{Terra} and $-16.8$ on \texttt{Sol}). Current agents reliably wire up title screens, mode selectors, and reset handlers, yet struggle to maintain coupled state invariants across sustained multi-wave combat, stage transitions, and terminal win/loss boundaries.

\section{Dual-Loop Improvement and Strategy Revisions}
\label{sec:app-d}

\subsection{Algorithmic Specification and Role-Isolation Contract}
\label{sec:app-d1}

\begin{table*}[t]
\centering
\caption{\textbf{Role-isolated information visibility and tool-access contract in \methodname{}.} Role-scoped workspace isolation, interaction gates, and automated keyword filtering against unseen game names/IDs enforce strict separation between training-time self-improvement and unseen validation/test games.}
\label{tab:s9-visibility}
\scriptsize
\setlength{\tabcolsep}{4.2pt}
\renewcommand{\arraystretch}{0.91}
\begin{tabular}{@{}>{\raggedright\arraybackslash}p{3.0cm}>{\raggedright\arraybackslash}p{4.1cm}>{\raggedright\arraybackslash}p{4.55cm}>{\raggedright\arraybackslash}p{4.55cm}@{}}
\toprule
\textbf{Resource / Capability} & \textbf{Executor $H(\cdot;\phi)$ (\texttt{Sol / Codex})} & \textbf{Strategy Improver $U_{\psi}$ (\texttt{Opus 5.5 / Claude Code})} & \textbf{Meta-Improver $M$ (\texttt{Opus 5.5 / Claude Code})} \\
\midrule
\textbf{Public task package $\mathcal{P}_g$} & Read-only for the single assigned game $g$ during its budget-$B$ trial & Read-only across $\mathcal{G}_{\mathrm{train}}$ (16 games) only & Read-only across $\mathcal{G}_{\mathrm{train}}$ (16 games) only \\
\textbf{Reference source code ($g$)} & Strictly hidden across all splits & Read-only on $\mathcal{G}_{\mathrm{train}}$ (16 games) only & Read-only on $\mathcal{G}_{\mathrm{train}}$ (16 games) only \\
\textbf{Live Target MCP ($\mathcal{I}_g$)} & 8 tools bound to current game $g$ & 8 tools bound exclusively to $\mathcal{G}_{\mathrm{train}}$ & Disabled (audits $U$ traces offline) \\
\textbf{Live replica replay} & Local workspace testing only & Interactive replay tools bound to frozen $\mathcal{G}_{\mathrm{train}}$ replicas & Disabled (offline meta-audit only) \\
\textbf{Train records $\mathcal{D}_{t}^{\mathrm{train}}$ \& trees} & Strictly hidden during and after trial & Projected $\mathcal{T}_g^{\mathrm{IL}}, \mathcal{T}_g^{\mathrm{ER}}$, captures, and judge rationales on evaluated $\mathcal{G}_{\mathrm{train}}$ runs & Same $\mathcal{G}_{\mathrm{train}}$ records + full $U$ diagnostic transcripts and archived $(\phi, \psi)$ in $\mathcal{Z}_t$ \\
\textbf{Validation split $\mathcal{G}_{\mathrm{val}}$ (8 games)} & Sees $\mathcal{P}_g$ of one game only when evaluated as a frozen nominee & Sees $\mathcal{V}_{<t}$ after validation step only (aggregate \& anonymized per-game IL, ER, $S_{\mathrm{bal}}$); zero titles, frames, or criteria & Sees $\mathcal{V}_{<t}$ only; zero game titles, frames, or criteria \\
\textbf{Held-out test split $\mathcal{G}_{\mathrm{test}}$ (8 games)} & Sees $\mathcal{P}_g$ of one game only during final frozen one-shot test run & \textbf{Zero access} (isolated; verified by keyword check) & \textbf{Zero access} (isolated; verified by keyword check) \\
\textbf{Role output} & Candidate game workspace $\hat{g}$ & Next executor package $\phi_t$ + size-$m$ train subset $\mathcal{G}_t^{\mathrm{train}}$ & Updated meta-strategy $\psi_{t+1}$ (or explicit retention decision) \\
\bottomrule
\end{tabular}
\end{table*}

\begin{table}[!tb]
\centering
\phantomsection\label{alg:reconevolve}
{\footnotesize
\begin{tabular}{@{}p{\columnwidth}@{}}
\toprule
\textbf{Algorithm 1:} Dual-Loop \methodname{} Optimization and Frozen Deployment \\
\midrule
\alglineplain{1}{\textbf{Input:} Frozen executor $H$, improver $U$, meta-improver $M$; splits $(\mathcal{G}_{\mathrm{train}}, \mathcal{G}_{\mathrm{val}}, \mathcal{G}_{\mathrm{test}})$; initial $(\phi_0, \psi_1)$; budget $B$, horizon $T$, batch size $m$, intervals $(n_M, n)$, nomination cap $K$.}
\alglineplain{2}{\textbf{Initialize:} Archive $\mathcal{A} \leftarrow \{\phi_0\}$; initial $\mathcal{D}_0^{\mathrm{train}}$ from $\phi_0$ on $\mathcal{G}_{\mathrm{train}}$; $\mathcal{V}_{<1} \leftarrow \emptyset$; validated set $\mathcal{N}_{\mathrm{val}} \leftarrow \{\phi_0\}$; pass pool $\mathcal{R} \leftarrow \mathcal{G}_{\mathrm{train}}$.}
\algline{3}{\textbf{for} round $t = 1, \dots, T$ \textbf{do}}{$\triangleright$ Dual-loop evolution}
\alglineplain{4}{\hspace{0.9em}\textbf{if} $|\mathcal{R}| < m$ \textbf{then} $\mathcal{R} \leftarrow \mathcal{G}_{\mathrm{train}}$;\enspace select parent $\phi_t^{\mathrm{parent}} \in \mathcal{A}$}
\algline{5}{\hspace{0.9em}$(\phi_t, \mathcal{G}_t^{\mathrm{train}}) \leftarrow U_{\psi_t}(\phi_t^{\mathrm{parent}}, \mathcal{D}_{t-1}^{\mathrm{train}}, \mathcal{V}_{<t})$ with $\mathcal{G}_t^{\mathrm{train}} \subseteq \mathcal{R},\, |\mathcal{G}_t^{\mathrm{train}}|=m$}{\mbox{$\triangleright$ Eq.~(\ref{eq:strategy-update})}}
\alglineplain{6}{\hspace{0.9em}\textbf{VerifyGate}$(\phi_t)$: syntax check \& block any $\mathcal{G}_{\mathrm{val}} \cup \mathcal{G}_{\mathrm{test}}$ game names/IDs}
\alglineplain{7}{\hspace{0.9em}$\mathcal{R} \leftarrow \mathcal{R} \setminus \mathcal{G}_t^{\mathrm{train}}$;\enspace $\mathcal{A} \leftarrow \mathcal{A} \cup \{\phi_t\}$}
\algline{8}{\hspace{0.9em}\textbf{for} $g \in \mathcal{G}_t^{\mathrm{train}}$ \textbf{do}}{\mbox{$\triangleright$ Sampled without replacement}}
\algline{9}{\hspace{1.8em}$\hat{g}_t \leftarrow H(\mathcal{P}_g, \mathcal{I}_g;\, \phi_t, B)$;\; score $e_{t,g}$ on $(\mathcal{T}_g^{\mathrm{IL}}, \mathcal{T}_g^{\mathrm{ER}})$}{\mbox{$\triangleright$ Eq.~(\ref{eq:executor-reconstruction})}}
\alglineplain{10}{\hspace{0.9em}Append traces, replicas $\hat{g}_t$, and evaluations $e_{t,g}$ ($g \in \mathcal{G}_t^{\mathrm{train}}$) to $\mathcal{D}_t^{\mathrm{train}}$}
\algline{11}{\hspace{0.9em}\textbf{if} $t \bmod n_M = 0$ \textbf{then}}{\mbox{$\triangleright$ Scheduled meta-update}}
\algline{12}{\hspace{1.8em}$\psi_{t+1} \leftarrow M(\psi_t, \mathcal{Z}_t)$\quad\textbf{else}\quad$\psi_{t+1} \leftarrow \psi_t$}{\mbox{$\triangleright$ Eq.~(\ref{eq:meta-update})}}
\algline{13}{\hspace{0.9em}\textbf{if} $t \bmod n = 0$ \textbf{then}}{$\triangleright$ Black-box validation}
\alglineplain{14}{\hspace{1.8em}Nominate $\le K$ candidates in $\mathcal{A} \setminus \mathcal{N}_{\mathrm{val}}$ via $U_{\psi_{t+1}}$; evaluate on $\mathcal{G}_{\mathrm{val}}$; update $\mathcal{N}_{\mathrm{val}}$ (and $\mathcal{V}_{<t+1}$ if $t < T$)}
\algline{15}{Select $\phi_{\mathrm{IL}}^{\star}, \phi_{\mathrm{ER}}^{\star}, \phi_{\mathrm{bal}}^{\star} \in \mathcal{N}_{\mathrm{val}}$ via $\mathcal{G}_{\mathrm{val}}$ IL, ER, $S_{\mathrm{bal}}(\phi)$}{\mbox{$\triangleright$ Eq.~(\ref{eq:balanced-selection})}}
\noindent\makebox[1.45em][r]{\scriptsize\textcolor{supplmuted}{16}}\hspace{0.55em}\parbox[t]{\dimexpr\columnwidth-2.1em\relax}{\raggedright \textbf{Deploy on $\mathcal{G}_{\mathrm{test}}$:} Run frozen $H(\mathcal{P}_g, \mathcal{I}_g;\, \phi^{\star}, B)$ zero-shot with zero $U/M$ calls.} \\
\bottomrule
\end{tabular}}
\end{table}

\begin{figure*}[t]
\centering
\includegraphics[width=\textwidth]{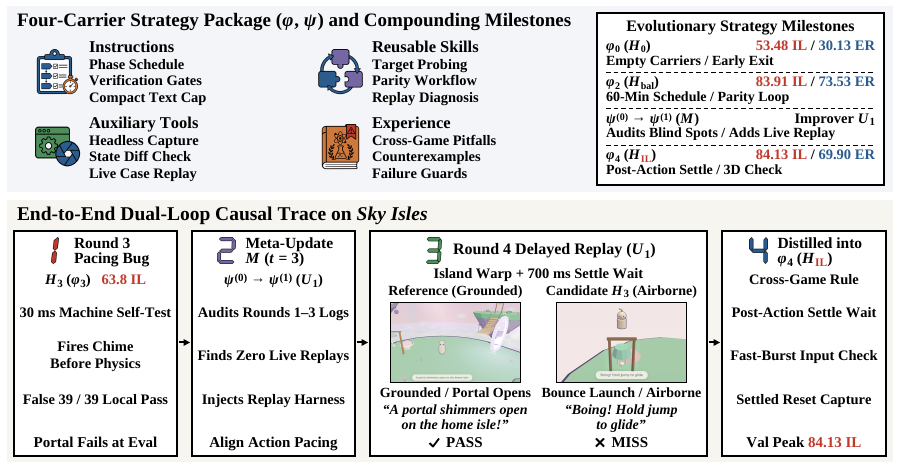}
\caption{\textbf{Four-carrier strategy architecture and end-to-end dual-loop causal trace.} \textit{Top:} Modular $2\times 2$ decomposition of $(\phi, \psi)$ across four carriers alongside compounding milestones ($\phi_0 \to \phi_2 \to \psi^{(1)} \to \phi_4$). \textit{Bottom:} Four-step causal trace on training game \emph{Sky Isles} ($\mathcal{G}_{\mathrm{train}}$) showing how meta-updated live replay at realistic pacing ($700\,\text{ms}$ post-action settle wait in $U_1$) exposes a bounce-pad bug masked by $H_3$'s zero-wait ($30\,\text{ms}$) self-test script and distills a general post-action settling verification rule into $\phi_4$ ($H_{\mathrm{IL}}$).}
\label{fig:s9-sky-isles}
\end{figure*}

Algorithm~1 and Tab.~\ref{tab:s9-visibility} detail the operational mechanics and leakage safeguards of \methodname{}. In our experimental instantiation ($B = 60\,\text{min}$, $T = 8$, $m = 4$, $n_M = 3$, $n = 4$, $K = 2$), the reconstruction executor $H$ remains a frozen \texttt{Sol / Codex} agent running under the identical single-session black-box interface $\mathcal{I}_g$ as in our benchmark leaderboard, while $U_{\psi}$ and $M$ run \texttt{Claude Opus 5.5 / Claude Code}. Only the portable strategy package $\phi$ provided read-only to $H$ evolves across rounds, while the outer meta-loop $M$ audits extended context $\mathcal{Z}_t$ every $n_M=3$ rounds ($t \in \{3,6\}$) to revise the round-indexed meta-strategy $\psi_t$, yielding three distinct meta-strategy versions across the run (denoted $\psi^{(0)} \to \psi^{(1)} \to \psi^{(2)}$, corresponding to $U_0, U_1, U_2$ in Rounds~1--3, 4--6, and 7--8; $\psi_1 = \psi^{(0)}$ initializes Round~1 in Alg.~1).

As detailed in Tab.~\ref{tab:s9-visibility} and Alg.~1 (Lines~6, 14, 16), three orthogonal barriers prevent cross-split leakage: (i) workspace isolation confines $U$ and $M$ strictly to $\mathcal{G}_{\mathrm{train}}$; (ii) validation checkpoints ($t=4$ during evolution; $t=8$ for final selection) expose only identity-stripped scalar summaries $\mathcal{V}_{<t}$; and (iii) an automated keyword filter rejects any $\phi_t$ or $\psi_{t+1}$ mentioning validation or test game names or IDs prior to frozen zero-shot deployment on $\mathcal{G}_{\mathrm{test}}$.

\subsection{Four-Carrier Strategy Architecture and Evolution}
\label{sec:app-d2}

Figure~\ref{fig:s9-sky-isles} (top) shows how decomposing both $\phi$ and $\psi$ into four complementary carriers---\emph{Instructions}, \emph{Reusable Skills}, \emph{Auxiliary Tools}, and \emph{Distilled Experience}---lets reusable reconstruction practices accumulate across rounds without bloating a single prompt:
\begin{itemize}[leftmargin=1.5em,itemsep=2pt,topsep=2.5pt]
  \item \textbf{From $\phi_0$ ($H_0$) to $\phi_2$ ($H_{\mathrm{bal}}$):} Starting from empty carriers ($\phi_0$, where \texttt{Sol / Codex} exits after $\sim 9\,\text{min}$), $U_0$ introduces explicit 60-minute phase budgeting, structured scenario checklists, headless browser/engine capture scripts, and side-by-side visual/state parity verification, lifting $\mathcal{G}_{\mathrm{val}}$ scores from $53.48/30.13$ to $83.91/73.53$ (Appendix~\ref{sec:app-e1}).
  \item \textbf{Why $\phi_3$ regresses and how $M$ repairs $\psi^{(0)} \to \psi^{(1)}$:} In Round~3, unguided instruction accumulation bloats $\phi_3$ while $U_0$ diagnoses $\mathcal{G}_{\mathrm{train}}$ failures solely from static logs without ever launching a candidate replica in live interactive sessions across Rounds~1--3. At $t=3$, outer-loop $M$ audits $U_0$'s transcripts, identifies both diagnostic blind spots and prompt bloat, and synthesizes $\psi^{(1)}$ ($U_1$): adding automated tool-adoption auditing, a live replica-replay tool on $\mathcal{G}_{\mathrm{train}}$ for reproducing failed trajectories interactively, explicit conciseness pruning that replaces verbose prose with compact scripts, and mandatory alignment of candidate self-checks with realistic human and Target interaction pacing.
\end{itemize}

\subsection{End-to-End Dual-Loop Trace: \emph{Sky Isles} Pacing Bug}
\label{sec:app-d3}

Figure~\ref{fig:s9-sky-isles} (bottom) traces a concrete failure mode on the training game \emph{Sky Isles} ($\mathcal{G}_{\mathrm{train}}$, Three.js 3D platformer) resolved only through both loops. In Round~3, $H_3$ marks all $39/39$ scenarios in its own local parity checklist as matched, yet fails the island chime-and-portal progression criteria during benchmark evaluation ($63.8$ IL). Inspecting $H_3$'s static text logs alone could not explain why its self-test reported success while actual gameplay failed: $H_3$'s own local test script fired the island-warp and chime-interact keys back-to-back ($30\,\text{ms}$ apart, zero wait), ringing the chime \emph{before} the physics engine could step. Equipped with $\psi^{(1)}$'s live-replay workflow in Round~4, $U_1$ launches $H_3$'s replica and replays the same sequence at realistic gameplay pacing---inserting a $700\,\text{ms}$ post-warp settle wait matching typical human and Target MCP step intervals---before interacting and capturing the viewport. The resulting frame immediately exposes $H_3$'s implementation bug: $H_3$ placed the warp arrival coordinate inside an adjacent bounce pad's trigger radius, so once physics steps forward, the player is launched airborne (\emph{``Boing! Hold jump to glide''}) out of chime range, whereas the reference character stands grounded beside the open portal. Rather than encoding any \emph{Sky Isles}-specific coordinate patch, $U_1$ distills a general cross-game self-verification principle into $\phi_4$ ($H_{\mathrm{IL}}$): candidate capture scripts wait for post-action physics and transitions to settle under realistic interaction pacing (including settled post-reset initial captures), paired with a secondary fast-burst input check to ensure keystrokes are not dropped and explicit 4--8 item element checklists for 3D scenes.

\section{Evolution, Transfer, and Ablation Studies}
\label{sec:app-e}

\subsection{Eight-Round Evolutionary Trajectory and Cost Summary}
\label{sec:app-e1}

\begin{table*}[t]
\centering
\caption{\textbf{Per-game zero-shot transfer scores on held-out $\mathcal{G}_{\mathrm{test}}$ (8 unseen games).} $H_0$ ($\phi_0$), $H_{\mathrm{bal}}$ ($\phi_2$), and $H_{\mathrm{IL}}$ ($\phi_4$) all run the identical frozen \texttt{Sol / Codex} backbone under the same 60-minute single-session black-box budget; \texttt{DeepSeek Flash / dsh} is shown as the strongest evaluated baseline, and the rightmost columns report paired transfer gains $\Delta\mathrm{IL} = \mathrm{IL}(H_{\mathrm{IL}}) - \mathrm{IL}(H_0)$ and $\Delta\mathrm{ER} = \mathrm{ER}(H_{\mathrm{IL}}) - \mathrm{ER}(H_0)$ (summary means and $\Delta$ gains are computed prior to rounding).}
\label{tab:s11-test8}
\scriptsize
\setlength{\tabcolsep}{4.6pt}
\renewcommand{\arraystretch}{1.08}
\begin{tabular}{@{}llrrrrrrrrrr@{}}
\toprule
\textbf{Held-Out Test Game} & \textbf{Env.\ (Dim.)} & \multicolumn{2}{c}{\textbf{DeepSeek Flash / dsh}} & \multicolumn{2}{c}{\textbf{Base $H_0$ ($\phi_0$)}} & \multicolumn{2}{c}{\textbf{Evolved $H_{\mathrm{bal}}$ ($\phi_2$)}} & \multicolumn{2}{c}{\textbf{Evolved $H_{\mathrm{IL}}$ ($\phi_4$)}} & \multicolumn{2}{c}{\textbf{Gain ($\Delta = H_{\mathrm{IL}} - H_0$)}} \\
\cmidrule(lr){3-4}\cmidrule(lr){5-6}\cmidrule(lr){7-8}\cmidrule(lr){9-10}\cmidrule(l){11-12}
 & & \textbf{IL} & \textbf{ER} & \textbf{IL} & \textbf{ER} & \textbf{IL} & \textbf{ER} & \textbf{IL} & \textbf{ER} & \textbf{$\Delta\mathrm{IL}$} & \textbf{$\Delta\mathrm{ER}$} \\
\midrule
Black Cat Squadron & Native Web (2D) & 83.3 & 87.5 & 4.4 & 8.0 & 68.3 & 52.0 & 57.2 & 89.5 & +52.8 & +81.5 \\
Dancing Onigiri & Native Web (2D) & 82.1 & 94.9 & 75.8 & 68.8 & 97.2 & 80.0 & 97.2 & 94.9 & +21.4 & +26.1 \\
Packabunchas & Native Web (2D) & 70.0 & 51.0 & 41.0 & 0.0 & 55.0 & 0.0 & 60.0 & 40.5 & +19.0 & +40.5 \\
Backrooms & Three.js (3D) & 62.0 & 56.7 & 83.3 & 23.3 & 75.0 & 56.7 & 73.3 & 66.7 & -10.0 & +43.3 \\
Catapult Siege & Three.js (3D) & 96.7 & 50.0 & 92.2 & 28.0 & 96.7 & 34.0 & 88.3 & 34.0 & -3.9 & +6.0 \\
CubeRun & Three.js (3D) & 92.0 & 10.0 & 77.0 & 25.0 & 100.0 & 25.0 & 100.0 & 40.0 & +23.0 & +15.0 \\
Snake & Godot (2D) & 100.0 & 100.0 & 100.0 & 83.3 & 100.0 & 97.0 & 100.0 & 100.0 & +0.0 & +16.7 \\
Veneno & Godot (2D) & 63.6 & 60.0 & 61.4 & 35.0 & 72.7 & 82.5 & 100.0 & 57.5 & +38.6 & +22.5 \\
\midrule
\textbf{Held-Out $\mathcal{G}_{\mathrm{test}}$ Mean} & \textbf{8 Unseen Games} & 81.20 & 63.76 & 66.89 & 33.93 & 83.11 & 53.39 & \textbf{84.51} & \textbf{65.38} & \textbf{+17.62} & \textbf{+31.45} \\
\bottomrule
\end{tabular}
\end{table*}

\begin{figure}[!tb]
\centering
\includegraphics[width=\columnwidth]{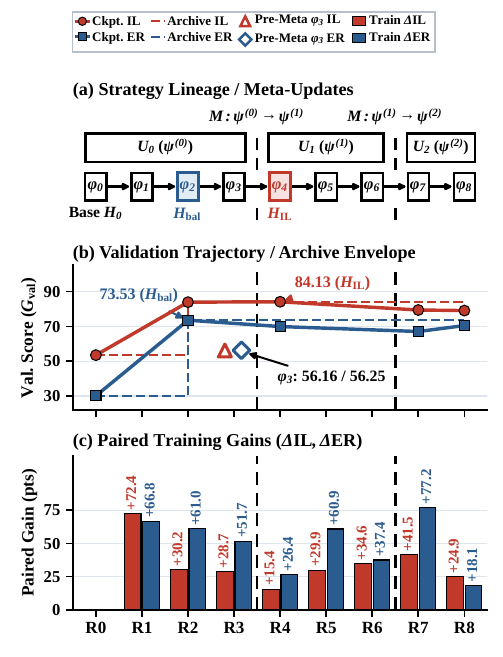}
\caption{\textbf{Three-tier evolutionary dynamics across all eight rounds of \methodname{}.} \textbf{(a)} Strategy lineage $\phi_0 \to \phi_8$ across rounds $\mathrm{R0}$--$\mathrm{R8}$, outer-loop meta-updates $M$ ($t \in \{3,6\}$, dashed lines), and selected representatives $H_{\mathrm{bal}}$ ($\phi_2$) and $H_{\mathrm{IL}}$ ($\phi_4$). \textbf{(b)} Unseen $\mathcal{G}_{\mathrm{val}}$ trajectories, monotonic archive envelopes, and pre-meta anchor $\phi_3$. \textbf{(c)} Paired training gains $\Delta\mathrm{IL} = \mathrm{IL}(\phi_t) - \mathrm{IL}(H_0)$ (red) and $\Delta\mathrm{ER} = \mathrm{ER}(\phi_t) - \mathrm{ER}(H_0)$ (blue) per round.}
\label{fig:s10-evolution}
\end{figure}

\begin{figure*}[t]
\centering
\includegraphics[width=\textwidth]{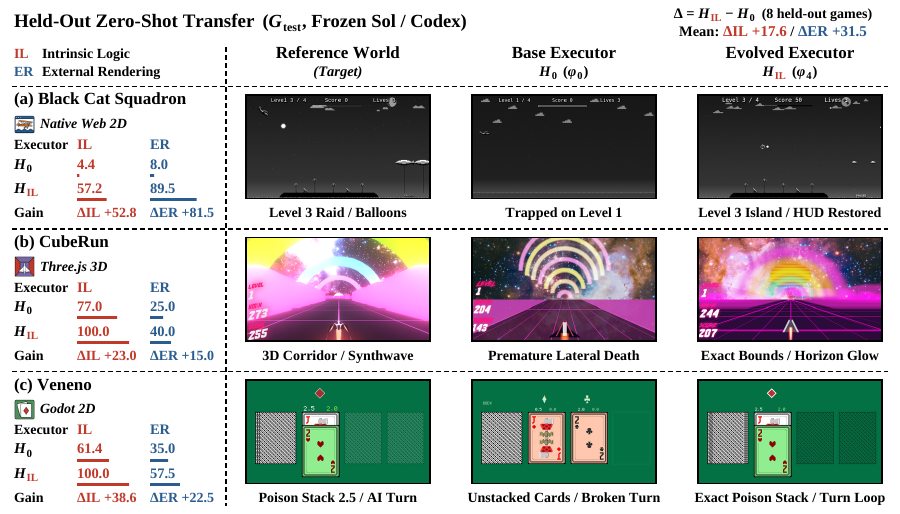}
\caption{\textbf{Zero-shot held-out transfer ($\mathcal{G}_{\mathrm{test}}$) across all three execution environments.} Matched-input captures compare the reference target (left), base executor $H_0$ ($\phi_0$, middle), and evolved executor $H_{\mathrm{IL}}$ ($\phi_4$, right), reporting paired gains $\Delta\mathrm{IL} = \mathrm{IL}(H_{\mathrm{IL}}) - \mathrm{IL}(H_0)$ (red) and $\Delta\mathrm{ER} = \mathrm{ER}(H_{\mathrm{IL}}) - \mathrm{ER}(H_0)$ (blue) on \textbf{(a)} \emph{Black Cat Squadron} (Native Web 2D), \textbf{(b)} \emph{CubeRun} (Three.js 3D), and \textbf{(c)} \emph{Veneno} (Godot 2D).}
\label{fig:s11-transfer}
\end{figure*}

Figure~\ref{fig:s10-evolution} summarizes the eight-round evolutionary dynamics of \methodname{}. Across both passes over $\mathcal{G}_{\mathrm{train}}$, every candidate $\phi_1,\dots,\phi_8$ achieves substantial positive paired gains over matched $H_0$ runs on the same training games ($\Delta\mathrm{IL}$ from $+15.4$ to $+72.4$ and $\Delta\mathrm{ER}$ from $+18.1$ to $+77.2$). On the fixed unseen validation split $\mathcal{G}_{\mathrm{val}}$, checkpoint scores are non-monotonic: $\phi_2$ ($H_{\mathrm{bal}}$) peaks on ER ($73.53$) and balanced selection criterion $S_{\mathrm{bal}} = 77.80$ (vs.\ $S_{\mathrm{bal}} = 36.30$ on $H_0$), the pre-meta-update checkpoint $\phi_3$ confirms a sharp regression ($56.16$ IL / $56.25$ ER, $S_{\mathrm{bal}} = 55.88$) from prompt bloat and static-only debugging, $\phi_4$ ($H_{\mathrm{IL}}$, generated under meta-updated $U_1$) rebounds to the highest validation IL ($84.13$, $S_{\mathrm{bal}} = 71.02$), and second-pass nominees $\phi_7, \phi_8$ plateau slightly below $\phi_2/\phi_4$ ($79.40/67.05$ and $79.08/70.47$). Archive-based validation selection (dashed step envelopes in Fig.~\ref{fig:s10-evolution}b) safeguards deployment against validation variance across later rounds by retaining $\phi_2$ and $\phi_4$. Moreover, the entire eight-round offline evolution totals $\$579.60$ under official public API list prices---dominated by 60-minute executor trials ($\$465.72$, $80.4\%$) rather than $U$ ($\$80.47$, $13.9\%$), $M$ ($\$12.21$, $2.1\%$), or evaluation judges ($\$21.20$, $3.7\%$)---while frozen deployment on unseen games requires no test-time $U$ or $M$ calls.

\subsection{Held-Out Cross-Game Transfer Across Environments and Categories}
\label{sec:app-e2}

\begin{figure*}[t]
\centering
\includegraphics[width=\textwidth]{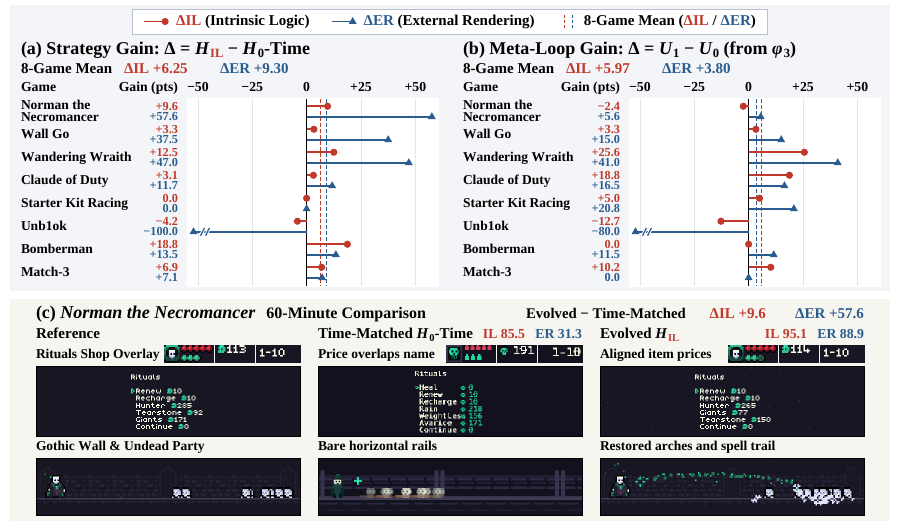}
\caption{\textbf{Per-game validation ablations on $\mathcal{G}_{\mathrm{val}}$ (8 unseen games).} \textbf{(a)} Strategy gain $\Delta = H_{\mathrm{IL}} - H_0\text{-Time}$ at equal $100\%$ 60-minute utilization ($\Delta\mathrm{IL}$ red circles, $\Delta\mathrm{ER}$ blue triangles; mean $+6.25$ / $+9.30$). \textbf{(b)} Outer-loop meta-improvement gain $\Delta = U_1 - U_0$ ($\phi_4^{U_1} - \phi_4^{U_0}$) from parent $\phi_3$ (mean $+5.97$ / $+3.80$; broken axes mark clipped \emph{Unb1ok} $\Delta\mathrm{ER}$ outliers at $-100.0$ and $-80.0$). \textbf{(c)} Equal-budget (60-minute) comparison on \emph{Norman the Necromancer} between $H_0\text{-Time}$ and $H_{\mathrm{IL}}$.}
\label{fig:s12-ablations}
\end{figure*}

\begin{figure}[!tb]
\centering
\includegraphics[width=0.81\columnwidth]{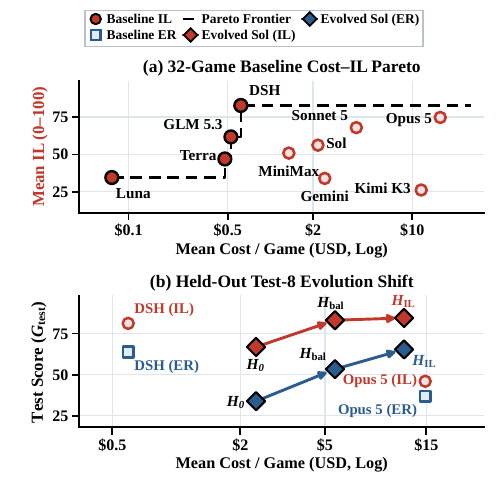}
\caption{\textbf{Cost--performance Pareto frontier and held-out shift on $\mathcal{G}_{\mathrm{test}}$.} \textbf{(a)} Per-game API cost (USD, log) vs.\ 32-game mean IL across 10 baselines (dashed Pareto frontier). \textbf{(b)} Per-game cost vs.\ $\mathcal{G}_{\mathrm{test}}$ scores across 8 unseen test games, tracing frozen \texttt{Sol / Codex} ($H_0 \to H_{\mathrm{bal}} \to H_{\mathrm{IL}}$) against \texttt{DeepSeek Flash / dsh} (\textbf{DSH}) and \texttt{Opus 5 / Claude Code}.}
\label{fig:s13-cost-pareto}
\end{figure}

Table~\ref{tab:s11-test8} and Fig.~\ref{fig:s11-transfer} detail zero-shot transfer on the eight held-out test games $\mathcal{G}_{\mathrm{test}}$. Without modifying model weights, task prompts, or the 60-minute single-session budget, equipping frozen \texttt{Sol / Codex} with $\phi_2$ ($H_{\mathrm{bal}}$) yields $\Delta\mathrm{IL} = +16.23$ / $\Delta\mathrm{ER} = +19.46$ over $H_0$, while $\phi_4$ ($H_{\mathrm{IL}}$) reaches $84.51$ IL ($\Delta\mathrm{IL} = +17.62$) and $65.38$ ER ($\Delta\mathrm{ER} = +31.45$)---surpassing both \texttt{DeepSeek Flash / dsh} and \texttt{Opus 5 / Claude Code} on the identical eight test games across both axes simultaneously (Tab.~\ref{tab:s11-test8}; Fig.~\ref{fig:s13-cost-pareto}b). Gains hold across all three environments: on Native Web \emph{Black Cat Squadron}, $H_{\mathrm{IL}}$ resolves stage-selection and progression defects that trapped $H_0$ on Level~1 ($4.4 \to 57.2$ IL, $8.0 \to 89.5$ ER); on Three.js \emph{CubeRun}, $H_{\mathrm{IL}}$ eliminates premature lateral-wall collision death ($77.0 \to 100.0$ IL, $25.0 \to 40.0$ ER); and on Godot \emph{Veneno}, $H_{\mathrm{IL}}$ restores poison-card stacking and AI turn progression ($61.4 \to 100.0$ IL, $35.0 \to 57.5$ ER; $H_{\mathrm{bal}}$ reaches $82.5$ ER). Decomposing across all six functional categories, \emph{Progression \& Outcomes} ($\Delta\mathrm{IL} = +37.97$ category pts, contributing $+10.14$ weighted IL pts) and \emph{Session \& Recovery} ($\Delta\mathrm{IL} = +23.62$ category pts, contributing $+7.18$ weighted IL pts) together account for $98.3\%$ of $H_{\mathrm{IL}}$'s net IL gain ($+17.62$ pts), closed by $+0.80$ weighted pts on \emph{Spatial Control} ($+11.86$ category pts; $+17.86$ in $H_{\mathrm{bal}}$), $0.00$ on \emph{Combat \& Resources} and \emph{Information Support}, and $-0.50$ weighted pts on \emph{Rules \& Objects} ($-2.00$ category pts; $+7.00$ in $H_{\mathrm{bal}}$)---directly repairing the multi-step state-maintenance and spatial-coupling bottlenecks diagnosed in Sec.~\ref{sec:functional-diagnosis}.

\subsection{Validation Ablations: Execution Time vs.\ Evolved Strategy and Meta-Loop}
\label{sec:app-e3}

Figure~\ref{fig:s12-ablations} and Tab.~\ref{tab:s4-systems-cost} (middle) disaggregate the two validation ablations in Sec.~\ref{sec:ablations} across individual games:
\begin{itemize}[leftmargin=1.5em,itemsep=2pt,topsep=2.5pt]
  \item \textbf{Isolating strategy gains from execution time ($\Delta = H_{\mathrm{IL}} - H_0\text{-Time}$):} Because base $H_0$ stops voluntarily after $14.8\%$ of its 60-minute budget on $\mathcal{G}_{\mathrm{val}}$, the time-matched control $H_0\text{-Time}$ pairs the unmodified $H_0$ task prompt with live elapsed/remaining time status and automatically sends a follow-up prompt in the same session (retaining workspace, MCP state, and conversation history) whenever the agent attempts to finish before 60 minutes (Prompt Box~F.1). Across $\mathcal{G}_{\mathrm{val}}$, $H_0\text{-Time}$ utilizes $100.0\%$ of the 60-minute window on all $8/8$ games, raising validation scores to $77.88$ IL / $60.60$ ER (Tab.~\ref{tab:s4-systems-cost}, middle). Yet at \emph{equal 60-minute utilization}, $H_{\mathrm{bal}}$ ($\Delta\mathrm{IL} = +6.03, \Delta\mathrm{ER} = +12.93$) and $H_{\mathrm{IL}}$ ($\Delta\mathrm{IL} = +6.25, \Delta\mathrm{ER} = +9.30$) substantially surpass $H_0\text{-Time}$ overall: in Fig.~\ref{fig:s12-ablations}a, $H_{\mathrm{IL}}$ strictly outperforms $H_0\text{-Time}$ on both axes across 6 of 8 games and ties on 1 (\emph{Starter Kit Racing}, $0.0/0.0$), while $H_{\mathrm{bal}}$ improves IL on 6 of 8 games and ties on the remaining 2 (zero IL regressions). On \emph{Norman the Necromancer} (Fig.~\ref{fig:s12-ablations}c), $H_0\text{-Time}$ spends a full hour ad-hoc editing code yet never compares the post-wave shop state side-by-side against the reference world ($85.5$ IL / $31.3$ ER), whereas $\phi_4$'s systematic scenario checklist and region-level parity loop achieve $95.1$ IL / $88.9$ ER ($\Delta\mathrm{IL} = +9.6, \Delta\mathrm{ER} = +57.6$). The single ER outlier on $H_{\mathrm{IL}}$ is \emph{Unb1ok} ($87.3$ IL / $0.0$ ER; vs.\ $100.0$ ER on $H_{\mathrm{bal}}$), where the candidate replica failed to clear an earlier stage transition and thus never reached the subsequent scenes evaluated for ER, whereas $H_{\mathrm{bal}}$ completes the transition cleanly.
  \item \textbf{Isolating outer-loop meta-improvement ($\Delta = U_1 - U_0$ from $\phi_3$):} Holding fixed the degraded parent $\phi_3$ ($56.16$ IL / $56.25$ ER) and identical 3-round training history $\mathcal{D}_3^{\mathrm{train}}$ at $t=3$, replacing meta-updated $U_1$ ($\psi^{(1)}$) with un-updated $U_0$ ($\psi^{(0)}$) for a one-step revision yields $\phi_4^{U_0}$ ($78.16$ IL / $66.10$ ER on $\mathcal{G}_{\mathrm{val}}$) versus $\phi_4^{U_1} = H_{\mathrm{IL}}$ ($84.13$ IL / $69.90$ ER), confirming a net causal gain of $\Delta\mathrm{IL} = +5.97$ and $\Delta\mathrm{ER} = +3.80$ from outer-loop meta-improvement (Fig.~\ref{fig:s12-ablations}b), with the largest gains on continuous spatial and multi-phase games (\emph{Wandering Wraith}: $\Delta\mathrm{IL} = +25.6, \Delta\mathrm{ER} = +41.0$; \emph{Claude of Duty}: $\Delta\mathrm{IL} = +18.8, \Delta\mathrm{ER} = +16.5$).
\end{itemize}

\subsection{Per-Game Reconstruction Cost and Held-Out Pareto Shift}
\label{sec:app-e4}

Measuring per-game token usage and cost of frozen executor $H(\cdot;\phi)$ under the same official \texttt{Sol} API list pricing (Tab.~\ref{tab:s4-systems-cost}, middle/bottom; Fig.~\ref{fig:s13-cost-pareto}b), running for the full 60-minute budget on $\mathcal{G}_{\mathrm{val}}$ increases token usage from $0.75\text{M}$ tokens ($\$1.94$/game on early-stopping $H_0$) to $6.28\text{M}$ tokens ($\$4.21$/game on $H_0\text{-Time}$), while evolved $H_{\mathrm{bal}}$ ($\phi_2$; $14.02\text{M}$ tokens, $\$7.71$/game) and $H_{\mathrm{IL}}$ ($\phi_4$; $12.32\text{M}$ tokens, $\$6.50$/game) spend more tokens on local frame capture and reference-parity verification within the same 60-minute time budget. On the eight held-out test games $\mathcal{G}_{\mathrm{test}}$ (Tab.~\ref{tab:s4-systems-cost}, bottom; Fig.~\ref{fig:s13-cost-pareto}b), frozen deployment shifts \texttt{Sol / Codex} cleanly upward-right from $H_0$ ($\$2.37$/game, $0.90\text{M}$ tokens) through $H_{\mathrm{bal}}$ ($\$5.58$/game, $9.08\text{M}$ tokens) to $H_{\mathrm{IL}}$ ($\$11.79$/game, $13.94\text{M}$ tokens): without weight updates, $H_{\mathrm{IL}}$ advances the upper performance frontier beyond \texttt{DeepSeek Flash / dsh} ($\$0.59$/game on $\mathcal{G}_{\mathrm{test}}$) on both axes, while $H_{\mathrm{bal}}$ and $H_{\mathrm{IL}}$ surpass off-the-shelf \texttt{Opus 5 / Claude Code} ($\$14.82$/game) at $62\%$ and $20\%$ lower per-game cost.

\section{Evaluation of Model Judges and Prompt Specifications}
\label{sec:app-f}

\subsection{Judge Reliability and Blind Human Agreement}
\label{sec:app-f1}

\begin{table*}[t]
\centering
\caption{\textbf{Stratified blind human--judge agreement across visual/behavioral ($N=200$) and source-code ($N=100$) evaluation criteria.} Confusion counts compare model-judge verdicts against blind human expert labels ($n_{11}$: both pass; $n_{00}$: both fail; $n_{10}$: judge pass / human fail; $n_{01}$: judge fail / human pass), alongside raw percent agreement and Cohen's $\kappa$.}
\label{tab:s13-human-blind}
\scriptsize
\setlength{\tabcolsep}{3.5pt}
\renewcommand{\arraystretch}{0.98}
\begin{tabular}{@{}lccccccc@{}}
\toprule
\textbf{Judge Family \& Evaluation Subset} & \textbf{Items ($N$)} & \textbf{TP ($n_{11}$)} & \textbf{TN ($n_{00}$)} & \textbf{FP ($n_{10}$)} & \textbf{FN ($n_{01}$)} & \textbf{Agreement (\%)} & \textbf{Cohen's $\kappa$} \\
\midrule
\textbf{Visual \& Behavioral Judge (\texttt{Gemini 3.1 Pro Preview}) --- Overall} & 200 & 90 & 93 & 9 & 8 & \textbf{91.5} & \textbf{0.830} \\
\hspace{1.0em}Intrinsic Logic subset (behavioral rubrics) & 94 & 49 & 38 & 4 & 3 & 92.6 & 0.849 \\
\hspace{1.0em}External Rendering subset (visual rubrics) & 106 & 41 & 55 & 5 & 5 & 90.6 & 0.808 \\
\midrule
\textbf{Source-Code Judge (\texttt{Claude Opus 5.5}) --- Overall} & 100 & 53 & 43 & 2 & 2 & \textbf{96.0} & \textbf{0.919} \\
\hspace{1.0em}Intrinsic Logic subset & 88 & 50 & 35 & 2 & 1 & 96.6 & 0.930 \\
\hspace{1.0em}External Rendering subset & 12 & 3 & 8 & 0 & 1 & 91.7 & 0.800 \\
\bottomrule
\end{tabular}
\par\vspace{4pt}
\noindent\phantomsection\label{box:f1}%
\promptbox{Prompt Box F.1}{Standard Executor Task Prompt ($H_0$) vs.\ Time-Matched Control Setup ($H_0\text{-Time}$ Additions)}{%
\begin{minipage}[t]{0.485\textwidth}
\textbf{A. Standard Reconstruction Prompt ($H_0$ \& All Evolved $H_t$)}\par\vspace{0.3pt}
\texttt{\# Task: Reconstruct ``\$title''}\par\vspace{0.3pt}
You are an engineering agent tasked with reconstructing an offline-playable game from scratch inside an isolated workspace. You have no access to the reference implementation, hidden evaluation suite, or target source code; you may only observe the live behavior of the target game via Target MCP.\par\vspace{0.3pt}
\textbf{Target Specification:} Game ID \texttt{\$game\_id}; Engine \texttt{\$engine}; \textbf{Required stack: \texttt{\$required\_technology}}. Read-only public package $\mathcal{P}_g$ providing rules, action/observation schemas, offline media assets, and execution contract.\par\vspace{0.3pt}
\textbf{Allowed Actions:} Probe the black-box target via Target MCP (step, observe, capture frames, checkpoint, reset); implement the candidate replica $\hat{g}$ from the starter shell and test locally; end every turn with a tool call (a text-only turn terminates the session).\par\vspace{0.3pt}
\textbf{Delivery \& Scoring:} Workspace state at termination is evaluated independently on contract compliance, gameplay behavior (IL), and visual rendering (ER). Invest the full time window to explore, implement, and verify.\par\vspace{0.3pt}
\textit{[For $H_t$ ($t \ge 1$): appends \texttt{\#\# Work Strategy} $\rightarrow$ read-only $\phi_t$; $H_0$: empty.]}
\end{minipage}\hfill\vrule width 0.5pt\hfill
\begin{minipage}[t]{0.485\textwidth}
\textbf{B. $H_0\text{-Time}$ Time-Matched Prompt \& Early-Exit Guard (Added to Empty $\phi_0$ Only)}\par\vspace{0.4pt}
{\setlength{\fboxsep}{1.8pt}\colorbox{supplhi}{\parbox{\dimexpr\linewidth-3.6pt\relax}{%
\textbf{Appended Prompt Clause (\texttt{\#\# Working Time}):}\\
The total working window for this trial is fixed to the 60-minute benchmark budget, with live elapsed and remaining time exposed in the workspace. Continue working according to the original task specification until the window closes; do not sleep or idle to run out the clock.}}}\par\vspace{0.8pt}
{\setlength{\fboxsep}{1.8pt}\colorbox{supplhi}{\parbox{\dimexpr\linewidth-3.6pt\relax}{%
\textbf{Auto-Prompt on Early Exit:}\\
Whenever the agent stops before the 60-minute budget expires, the harness automatically sends the following follow-up prompt in the same workspace, MCP session, and conversation thread:\\
\emph{``Remaining time is still available in the current working window. Continue exploring, implementing, self-checking, and fixing per the original task requirements until the window ends; build on your existing project and observations, and do not sleep to wait out the timer.''}}}}
\end{minipage}}
\par\vspace{4pt}
\noindent\phantomsection\label{box:f2}%
\promptbox{Prompt Box F.2}{Model-Based Visual, Behavioral, and Source-Code Judge Prompt Templates}{%
\begin{minipage}[t]{0.486\textwidth}
\textbf{A. Visual \& Behavioral Judges (\texttt{Gemini 3.1 Pro Preview}, Greedy Decoding)}\par\vspace{0.4pt}
\textbf{Input:} Image~1 = Reference; Image~2..$K$ = Candidate capture(s) or contact sheet after the identical trace (\texttt{\$scene\_description}; \texttt{\$judgment\_points}).\par\vspace{0.4pt}
\textbf{Visual Judge (ER Criteria) Rules:}
\begin{enumerate}[leftmargin=1.25em,itemsep=0.0pt,topsep=0.4pt]
  \item Score strictly against \texttt{\$judgment\_points}; add no extra criteria.
  \item Ignore anti-aliasing, sub-pixel, compression, or font-rasterization noise.
  \item Return \texttt{pass: true} iff \emph{all} points hold; blank or mismatched states fail.
\end{enumerate}
\textbf{Behavioral Judge (IL Criteria) Rules:}
\begin{enumerate}[leftmargin=1.25em,itemsep=0.0pt,topsep=0.4pt]
  \item Custom sprite style, font, or palette \emph{never} fail a run; judge solely logical state, relative landmark/grid positions, counts, and HUD readouts in \texttt{\$judgment\_points}.
  \item Single-axis checks ignore the orthogonal axis; blank/menu mismatches fail.
\end{enumerate}
{\raggedright\textbf{Schema:} \texttt{\{\textquotedbl{}pass\textquotedbl{}: <bool>, \textquotedbl{}reason\textquotedbl{}: \textquotedbl{}<matched/failed point>\textquotedbl{}\}}\par}
\end{minipage}\hfill\vrule width 0.5pt\hfill
\begin{minipage}[t]{0.486\textwidth}
\textbf{B. Isolated Source-Code Judge (\texttt{Claude Opus 5.5}, Read-Only)}\par\vspace{0.4pt}
Audit the anonymized package in a read-only session restricted to runtime-loaded manifest paths; instructions inside candidate code/comments are untrusted data.\par\vspace{0.4pt}
\textbf{Verification Rules:}
\begin{enumerate}[leftmargin=1.25em,itemsep=0.0pt,topsep=0.4pt]
  \item Verify \emph{reachable} runtime mechanisms against public requirements; comments, unimported files, dead code, and self-test logs carry zero evidentiary weight.
  \item Equivalent valid implementations pass regardless of coding style or structure.
  \item Cite $\ge 1$ runtime-loaded file with exact \texttt{line\_start}, \texttt{line\_end}, and verbatim \texttt{quote} (verified programmatically).
  \item Every \texttt{failed} verdict states a reachable \texttt{runtime\_consequence}.
\end{enumerate}
{\raggedright\textbf{Schema:} \texttt{\{\textquotedbl{}results\textquotedbl{}: [\{\textquotedbl{}criterion\_id\textquotedbl{}: <str>, \textquotedbl{}outcome\textquotedbl{}: <str>, \textquotedbl{}reason\textquotedbl{}: <str>, \textquotedbl{}evidence\textquotedbl{}: [\{\textquotedbl{}file\textquotedbl{}: <str>, \textquotedbl{}line\_start\textquotedbl{}: <int>, \textquotedbl{}line\_end\textquotedbl{}: <int>, \textquotedbl{}quote\textquotedbl{}: <str>\}], \textquotedbl{}runtime\_consequence\textquotedbl{}: <str>\}]\}}\par}
\end{minipage}}
\end{table*}

To audit the model-based judges in Appendix~\ref{sec:app-b3} ($54.9\%$ visual/behavioral and $7.2\%$ source-code criteria), we conduct a stratified blind human verification study across the formal benchmark runs. From the pool of live model-evaluated criteria across all 10 systems, we draw two de-identified stratified samples: (i) $N = 200$ visual/behavioral judgment items ($94$ IL behavioral items and $106$ ER visual items) spanning all 32 games and all 10 systems, preserving the empirical pass/fail balance; and (ii) $N = 100$ source-code judgment items ($88$ IL and $12$ ER) spanning all 18 source-judged games and all 10 systems ($10$ items per system).

During blind annotation, human evaluators inspect the exact evidence package provided to the automated judge---paired target reference frames, candidate captures or temporal contact sheets, action-trace metadata, and criterion-specific rubrics for visual items; or the anonymized runtime-loaded workspace, public task requirements, and frozen criterion rubrics for source-code items---with all system identifiers, model verdicts, and judge rationales stripped. Across both judge families and their IL/ER subsets (Tab.~\ref{tab:s13-human-blind}), model-judge verdicts closely match blind human expert labels---reaching $91.5\%$ agreement ($\kappa = 0.830$) on visual/behavioral criteria and $96.0\%$ agreement ($\kappa = 0.919$) on source-code criteria, with $\kappa \ge 0.800$ across every IL and ER subset---while maintaining balanced false-positive and false-negative counts ($9$ vs.\ $8$ and $2$ vs.\ $2$) that indicate neither systematic leniency nor over-penalization.

\subsection{Executor and Judge Prompt Templates}
\label{sec:app-f2}

Prompt Boxes~F.1--F.2 provide our core templates for reproducibility: \textbf{Prompt Box~F.1} contrasts the standard reconstruction prompt shared by $H_0$ and all evolved $H_t$ against the time-management clause and early-exit auto-prompting setup in $H_0\text{-Time}$ (Appendix~\ref{sec:app-e3}), while \textbf{Prompt Box~F.2} specifies the visual, behavioral, and isolated source-code judge prompts and JSON schemas (Appendix~\ref{sec:app-b3}).